\documentclass[]{youtu} 

\usepackage{mathpazo}
\usepackage{graphicx}
\usepackage{natbib}
\setcitestyle{square,numbers,comma}
\usepackage{amsmath}
\usepackage{amssymb}
\usepackage{amsthm}
\usepackage{bm}
\usepackage{pifont}
\usepackage{array}

\newcommand{\cmark}{\ding{51}}
\newcommand{\xmark}{\ding{55}}

\newcounter{propnum}
\newenvironment{proposition}[1][]{%
  \refstepcounter{propnum}%
  \begin{tcolorbox}[
    breakable,
    enhanced,
    colback=youtuBg!65!white,
    colframe=youtuBlue,
    boxrule=0pt,
    leftrule=2.2pt,
    arc=2pt,
    top=5pt,
    bottom=5pt,
    left=8pt,
    right=8pt,
    before skip=8pt,
    after skip=8pt
  ]%
  \noindent\textbf{\color{youtuText}Proposition~\thepropnum%
    \if\relax\detokenize{#1}\relax\else\ (#1)\fi.}%
  \hspace{0.4em}\normalfont
}{%
  \end{tcolorbox}%
}

\newenvironment{restatedprop}[1]{%
  \begin{tcolorbox}[
    breakable,
    enhanced,
    colback=youtuBg!65!white,
    colframe=youtuBlue,
    boxrule=0pt,
    leftrule=2.2pt,
    arc=2pt,
    top=5pt,
    bottom=5pt,
    left=8pt,
    right=8pt,
    before skip=8pt,
    after skip=8pt
  ]%
  \noindent\textbf{\color{youtuText}Proposition~#1\ (Full Statement).}%
  \hspace{0.4em}\normalfont
}{%
  \end{tcolorbox}%
}

\title{Share the Cache, Rewrite the State: Early-Exit Prefill for Hybrid Linear-Attention LLMs}
\author{Yunjia Xi\textsuperscript{1}, Di Yin\textsuperscript{$1\dagger$}, Qiang Lin\textsuperscript{1}}

\affiliation{$^1$Tencent Youtu Lab}

\hypersetup{
    pdftitle={Share the Cache, Rewrite the State: Early-Exit Prefill for Hybrid Linear-Attention LLMs},
    pdfauthor={Yunjia Xi, Di Yin, Qiang Lin},
    pdfsubject={Machine Learning, Large Language Models},
    pdfkeywords={hybrid linear attention, early-exit prefill, KV cache sharing, state rewriting, LLM inference},
}

\AtBeginDocument{%
  \gdef\metadatalist{%
    {\small\textbf{\raisebox{-0.1em}{\includegraphics[height=1em]{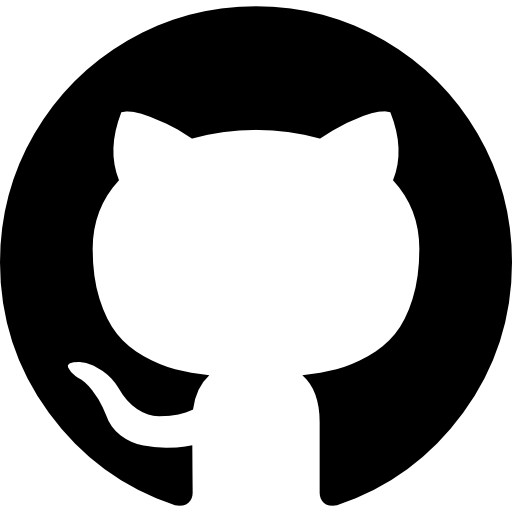}} Code:}
      \href{https://github.com/Tencent/TencentHyBridge}{\nolinkurl{https://github.com/Tencent/TencentHyBridge}}}%
  }%
}

\begin{document}

\abstract{Hybrid linear-attention models replace most full-attention layers 
with linear attention to cut decoding KV-cache memory, yet long-context 
prefill still propagates every prompt token through all layers. 
Cross-layer cache sharing enables \textbf{early-exit prefill} at 
an intermediate layer, but existing designs target only full-attention 
or sparse-attention models. On hybrid linear-attention backbones, 
directly sharing their recurrent states degrades quality. 
Full attention has a bilinear readout whose query and output 
projections can absorb cross-layer KV differences, 
whereas a linear-attention state is a lossy compression 
whose discarded information cannot be recovered at readout. 
We therefore introduce \textbf{HyBridge}, where 
full-attention layers share the KV cache and linear-attention 
layers independently rewrite their states. 
This allows prefill to exit early at the split point while 
cutting the KV cache in half. We implement this early-exit 
prefill engine in SGLang, achieving a $1.95\times$ prefill 
speedup at 1M context and a $1.83\times$ gain in online 
serving throughput. Across four model scales from 1B to 9B, 
HyBridge consistently achieves lower language modeling loss 
than iso-compute baselines, while matching or outperforming 
them on general and long-context benchmarks, and further 
scales to a 32B model with consistent loss and downstream gains.}
\maketitle

\begingroup
\renewcommand{\thefootnote}{}
\footnotetext{$\dagger$ Corresponding author.}
\endgroup

\vspace{-.1em}

\section{Introduction}
\label{sec:intro}

Modern large language model (LLM) applications, including agentic tool use~\citep{yao2023react,schick2023toolformer,yang2024sweagent,xi2026searchagent}, retrieval-augmented generation~\citep{lewis2020rag,guu2020realm,asai2024selfrag}, and long-document question answering~\citep{bai2024longbench,shaham2023zeroscrolls,an2023leval}, increasingly feature long prompts and short completions. Under such workloads, time-to-first-token (TTFT) latency and serving throughput are governed primarily by the prefill stage~\citep{zhong2024distserve,agrawal2024sarathi}. Hybrid linear-attention architectures, such as Jamba~\citep{lieber2024jamba}, MiniMax-01~\citep{minimax2025minimax01}, Kimi Linear~\citep{kimiteam2025kimilinear}, Qwen3.8-Next~\citep{qwenteam2026qwen38next}, and Kimi K3~\citep{kimiteam2026kimik3}, replace most full-attention layers with linear-attention layers that compress prefixes into fixed-size recurrent states. While these designs substantially ease the growing KV-cache memory and bandwidth bottleneck of standard Transformer decoding~\citep{kwon2023vllm}, prefill still passes every prompt token sequentially through every layer of the network, leaving long-context prefill compute expensive.

\begin{figure}[t]
    \centering
    \includegraphics[width=\textwidth]{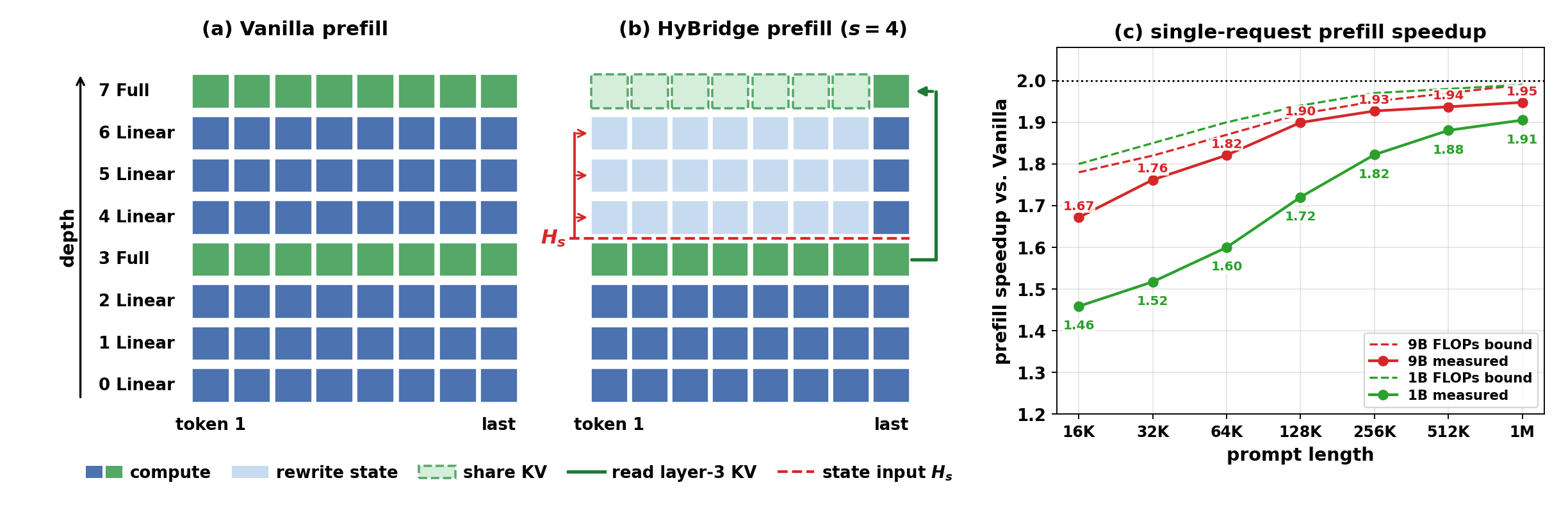}
    \caption{Overview of HyBridge illustrated on an 8-layer hybrid model (layers are 0-indexed). (a)~Vanilla prefill. (b)~HyBridge: linear layers rewrite states from split-point state $H_s$ and full layers share the KV cache of layer~3. (c)~Measured prefill speedups.}
    \label{fig:overview}
\end{figure}

A direct way to reduce prefill cost is cross-layer cache sharing. Subsequent decoding requires only the per-layer caches and the final prompt token's output distribution. If all later-layer caches depend solely on an intermediate hidden state, non-final prompt tokens can exit at that split point while only the final token traverses the remaining layers, a paradigm we call \textbf{early-exit prefill}. Prior works such as YOCO~\citep{sun2024yoco}, SwiftKV~\citep{qiao2024swiftkv}, HySparse2~\citep{wei2026hysparse2}, and DeepSeek-V4.1-Flash~\citep{deepseek2026v41flash} exploit this idea in full-attention or hybrid sparse-attention models by sharing or projecting upper KV caches from a lower layer. However, this approach does not transfer directly to hybrid linear-attention models. Modifying only full-attention layers leaves upper linear-attention layers coupled to sequential hidden states and prevents early exit, whereas sharing linear states across upper layers degrades language modeling quality.

This tension reflects a basic difference in how the two layer families write and
read their caches. Specifically, \textbf{full-attention caches can be shared,
whereas linear-attention states must be rewritten}. Because full attention applies
a bilinear readout over cached keys and values, linear differences in shared keys
and values can be absorbed by each reading layer's query and output projections.
As a result, full-attention layers tolerate cross-layer KV sharing well.
In contrast, a linear-attention state is a lossy compression, so information
discarded by one layer's decay cannot be recovered at readout by another,
making linear attention highly sensitive to state sharing.
Rewriting each upper linear-attention state from a shared earlier hidden
representation with layer-specific write projections avoids this loss while
enabling early-exit prefill.

Based on this observation, we propose \textbf{HyBridge} (Figure~\ref{fig:overview}). Given a split point $s$ along network depth, set to $s = L/2$ by default, all full-attention layers at or above $s$ share the KV cache of the last pre-split full-attention layer (\emph{Share the Cache}), whereas all linear-attention layers at or above $s$ independently rewrite their recurrent states from the split-point hidden state $H_s$ (\emph{Rewrite the State}). During prefill, the lower half processes all prompt tokens, the upper half executes only linear-state writing for prefix tokens, and only the final token runs through the remaining layers in full. HyBridge trains end-to-end from scratch with no extra training FLOPs while halving the KV cache. To convert these compute savings into wall-clock latency reductions, we build an early-exit prefill engine in SGLang~\citep{zheng2024sglang} with cross-layer batched state recurrence and full compatibility with prefix caching, chunked prefill, and CUDA graphs.
Our main contributions are summarized below.
\begin{enumerate}
    \item We characterize the asymmetry between KV caches and linear-attention states, introduce \textbf{HyBridge}, and validate both our design criterion and the gradient co-adaptation behind its quality.
    \item We implement a three-stage early-exit prefill engine in SGLang, achieving $1.95\times$ prefill speedup at 1M context and a $1.83\times$ gain in serving throughput under an equal KV-memory budget on a 9B model.
    \item Across four model scales from 1B to 9B, HyBridge consistently achieves lower loss than iso-compute baselines, while matching or exceeding them across 10 general benchmarks and long-context evaluations, and further scaling to a 32B model.
\end{enumerate}

\section{Background}
\label{sec:background}

\subsection{Hybrid Linear-Attention Models}
\label{sec:bg-hybrid}

Hybrid linear-attention models interleave a small number of full-attention layers with a majority of linear-attention layers, combining the exact retrieval capability of softmax attention with the long-context efficiency of recurrent token mixers. Linear-attention and state-space models, including RetNet~\citep{sun2023retnet}, Mamba2~\citep{dao2024mamba2}, GLA~\citep{yang2024gla}, DeltaNet~\citep{yang2024deltanet}, Gated DeltaNet~\citep{yang2025gateddeltanet}, and KDA~\citep{kimiteam2025kimilinear}, compress historical context into fixed-size states. This yields linear per-layer compute and constant memory with respect to sequence length. Because purely linear models lag behind standard Transformers~\citep{vaswani2017attention} on long-range exact recall, recent frontier models such as Jamba~\citep{lieber2024jamba}, MiniMax-01~\citep{minimax2025minimax01}, Qwen3.8-Next~\citep{qwenteam2026qwen38next}, and Kimi K3~\citep{kimiteam2026kimik3} adopt hybrid designs that pair a few full-attention layers with many linear layers. These hybrids preserve long-context quality while drastically reducing decode-time KV memory and bandwidth. Since such designs primarily target decoding efficiency, HyBridge is orthogonal and further reduces prefill computation and KV-cache footprint on top of hybrid linear-attention backbones.

Throughout this paper, let $L$ denote the total number of layers, 0-indexed as $l \in \{0, \dots, L-1\}$. We denote by $\mathcal{A}$ and $\mathcal{R}$ the index sets of full-attention and linear-attention layers, respectively. We write $H_l \in \mathbb{R}^{T \times d}$ for the input hidden states to layer~$l$, which is equivalently the output of layer~$l-1$, and $x_t^{(l)}$ for the vector at token position~$t$, abbreviated as $x_t$ when the layer is clear from context.

\subsection{Cache Writes and Reads in Both Layer Types}
\label{sec:bg-readwrite}

Both attention families decompose cleanly into a \emph{write} phase that maps token inputs into persistent caches and a \emph{read} phase that queries those caches to produce layer outputs. For a full-attention layer $l \in \mathcal{A}$, each position writes an entry into a cache that grows linearly with sequence length. Across MHA~\citep{vaswani2017attention}, GQA~\citep{ainslie2023gqa}, and MLA~\citep{deepseek2024v2}, every cached entry is a linear projection $c_j^{(l)} = W_C^{(l)} x_j$, from which keys and values are obtained linearly as
\begin{equation}
k_j^{(l)} = U_K^{(l)} c_j^{(l)},\qquad
v_j^{(l)} = U_V^{(l)} c_j^{(l)},\qquad
o_t^{(l)} = W_O^{(l)} \sum_{j \le t} \mathrm{softmax}_j\!\left(\frac{q_t^{(l)\top} k_j^{(l)}}{\sqrt{d_k}}\right) v_j^{(l)},\qquad
q_t^{(l)} = W_Q^{(l)} x_t .
\label{eq:full-attn}
\end{equation}
The three variants differ only in cache parameterization. MHA caches per-head keys and values with selection matrices $U_K$ and $U_V$, GQA shares KV heads across groups of query heads, and MLA caches a low-rank latent vector reconstructed via up-projection matrices $U_K$ and $U_V$. In all cases, the layer output applies a linear map to cached entries followed by bilinear scoring against the query. This structural property forms the basis of our theoretical analysis in Section~\ref{sec:method-theory}.

For a linear-attention layer $l \in \mathcal{R}$, the entire prefix is compressed into a length-invariant matrix state $S_t^{(l)} \in \mathbb{R}^{d_k \times d_v}$. Taking the gated delta rule used in Gated DeltaNet~\citep{yang2025gateddeltanet} and KDA~\citep{kimiteam2025kimilinear} as a representative formulation, we have
\begin{equation}
S_t^{(l)} = \bigl(I - \beta_t k_t k_t^\top\bigr)\,\mathrm{Diag}(\alpha_t)\,S_{t-1}^{(l)} + \beta_t k_t v_t^\top,\qquad
o_t^{(l)} = W_O^{(l)}\, S_t^{(l)\top} q_t,
\label{eq:linear-attn}
\end{equation}
where the write parameters $\omega_t = (k_t, v_t, \alpha_t, \beta_t) = \phi_l(x_{t-K+1:t}^{(l)})$ are produced by layer-$l$'s input projections together with a $K$-tap causal short convolution (discussed below). Here $\alpha_t \in (0,1]^{d_k}$ governs channel-wise forgetting, $\beta_t \in (0,1)$ controls write strength, and the delta factor $I - \beta_t k_t k_t^\top$ erases the existing component along $k_t$ prior to writing. Setting $\alpha_t \equiv \mathbf{1}$, $\beta_t \equiv 1$, and removing the delta factor recovers classical decay-free linear attention $S_t = S_{t-1} + k_t v_t^\top$.

This read--write decomposition pinpoints the computational boundary of prefill. Decoding consumes only each layer's cached state, namely full-attention KV caches and final linear-attention states $S_T$, together with the output at the last prompt token. Intermediate readouts at earlier prompt positions serve solely to construct inputs for deeper layers. Once a set of upper layers no longer depends on those deeper intermediate outputs to construct their caches, they need only process the final token during prefill.

\subsection{Related Work and Design-Space Comparison}
\label{sec:bg-related}

Several prior methods skip upper-layer prefill computation by tying deep caches to shallow representations, but all were conceived for pure full-attention or hybrid sparse-attention architectures. \textbf{Sharing} approaches directly reuse earlier KV tensors. For instance, YOCO~\citep{sun2024yoco} lets all upper layers read a single lower-half KV cache, while CLA~\citep{brandon2024cla} shares KV caches across adjacent full-attention layers. \textbf{Bridging} approaches instead re-project per-layer KV caches from an intermediate hidden state. HySparse2~\citep{wei2026hysparse2} projects upper-layer KV caches from a mid-network representation during pretraining, SwiftKV~\citep{qiao2024swiftkv} achieves a similar shallow KV projection via post-training distillation, and DeepSeek-V4.1-Flash~\citep{deepseek2026v41flash} augments bridging with bounded replay that recomputes only the trailing 128 tokens for upper sliding-window layers.

Extending these schemes to hybrid linear-attention models requires additionally specifying how upper-half linear-attention states are constructed. Because CLA and YOCO share KV caches across full-attention layers, their natural extension also shares linear states. Likewise, because HySparse2 projects each upper layer's KV cache from $H_s$, its natural extension projects and rewrites each upper linear layer's state from $H_s$. Table~\ref{tab:design-space} compares these extensions along key architectural properties and paired 1B pretraining continuation-loss differences, with full details deferred to Appendix~\ref{app:design-space}.

\begin{table}[t]
    \centering
    \caption{Properties and 1B pilot comparison when extending existing cross-layer caching schemes to hybrid linear-attention models. \emph{Exact} indicates mathematical equivalence between early-exit prefill and a full forward pass, and \emph{Cont.\ $\Delta$} denotes the paired held-out continuation-loss difference relative to Vanilla, where lower is better.}
    \label{tab:design-space}
    \footnotesize
    \setlength{\tabcolsep}{4pt}
    \begin{tabular}{llccccc}
        \toprule
        Method & Original Backbone & Hybrid-Linear Extension & Early Exit & Exact & KV Save & Cont.\ $\Delta$ \\
        \midrule
        HySparse2~\citep{wei2026hysparse2} & Hybrid sparse attn. & Bridged KV, rewritten state & \xmark & \cmark & \xmark & $-0.0098$ \\
        DeepSeek-V4.1-Flash~\citep{deepseek2026v41flash} & Hybrid sparse attn. & Bridged KV + bounded replay & \cmark & \xmark & \xmark & $+0.0122$ \\
        CLA / YOCO~\citep{brandon2024cla,sun2024yoco} & Full attention & Shared KV, shared state & \cmark & \cmark & \cmark & $+0.0061$ \\
        \textbf{HyBridge} & \textbf{Hybrid linear attn.} & \textbf{Shared KV, rewritten state} & \textbf{\cmark} & \textbf{\cmark} & \textbf{\cmark} & $\bm{-0.0140}$ \\
        \bottomrule
    \end{tabular}
\end{table}

Each existing extension sacrifices a critical property. HySparse2 retains the query-side causal short convolution in upper linear layers, making the final token's query depend on earlier tokens' upper-layer outputs and thus blocking single-token early exit. DeepSeek-V4.1-Flash's bounded replay discards linear-state contributions outside the trailing window, introducing approximation error and degrading continuation loss. CLA~/~YOCO achieves exact early exit and KV reduction, but sharing linear states clearly hurts language modeling quality relative to Vanilla. Trained jointly from scratch, HyBridge is the only design that simultaneously achieves exact early exit, $50\%$ KV reduction, and improved quality over the baseline.

Finally, early-exit prefill should be distinguished from two superficially related paradigms. Dynamic early-exit or layer-skipping methods for decoding, such as CALM~\citep{schuster2022calm} and LayerSkip~\citep{elhoushi2024layerskip}, skip deep layers during autoregressive generation to trade accuracy for throughput and alter the output distribution, whereas HyBridge exits early strictly during prefill and remains mathematically identical to a full forward pass. Cross-layer skip architectures such as ResFormer~\citep{zhou2025resformer} and DenseFormer~\citep{pagliardini2024denseformer} feed shallow values or hidden states into deeper layers to improve representation learning. Although structurally reminiscent of our cross-layer bridge, they do not support early-exit prefill.

\section{HyBridge}
\label{sec:method}

\subsection{One Split Point, Two Rules}
\label{sec:method-rules}

HyBridge selects a split point $s$ along network depth and uses its input representation $H_s$ as a cache bridge so that every cache at or above layer~$s$ depends exclusively on the lower half of the network. Across all upper-half layers $l \ge s$, HyBridge modifies \emph{only} how caches are written: every layer still computes its queries, residual connections, and FFN/MoE block on its own residual stream $H_l$ (with token-$t$ input $x_t^{(l)}$). Let $m = \max\{l \in \mathcal{A} : l < s\}$ denote the last full-attention layer preceding the split point. We apply two distinct rules for $l \ge s$.

\paragraph{Share the Cache (Full-Attention Layers).}
Every full-attention layer $l \in \mathcal{A}$ with $l \ge s$ omits its own key and value projections and instead reads directly from layer~$m$'s KV cache, keeping its own query and output projections on $x_t^{(l)}$,
\begin{equation}
o_t^{(l)} = W_O^{(l)} \sum_{j \le t} \mathrm{softmax}_j\!\left(\frac{q_t^{(l)\top} k_j^{(m)}}{\sqrt{d_k}}\right) v_j^{(m)},\qquad
q_t^{(l)} = W_Q^{(l)} x_t^{(l)} .
\label{eq:share-kv}
\end{equation}

\paragraph{Rewrite the State (Linear-Attention Layers).}
Every linear-attention layer $l \in \mathcal{R}$ with $l \ge s$ replaces its write input from $H_l$ with the split-point representation $H_s$: it applies its own normalization, write projections, and $K$-tap causal short convolutions ($\phi_l$) over $x_{t-K+1:t}^{(s)}$ to produce the write parameters $\omega_t^{(l)}$, and recurses its own state $S_t^{(l)}$ while still reading with its own residual input $x_t^{(l)}$,
\begin{equation}
\begin{aligned}
\omega_t^{(l)} &= \bigl(k_t^{(l)}, v_t^{(l)}, \alpha_t^{(l)}, \beta_t^{(l)}\bigr)
  = \phi_l\!\left(\mathrm{Norm}_l\bigl(x_{t-K+1:t}^{(s)}\bigr)\right), \qquad
S_t^{(l)} = U\bigl(S_{t-1}^{(l)};\, \omega_t^{(l)}\bigr), \\
o_t^{(l)} &= W_O^{(l)}\, S_t^{(l)\top} q_t^{(l)}, \qquad
q_t^{(l)} = W_Q^{(l)} x_t^{(l)},
\end{aligned}
\label{eq:rewrite-state}
\end{equation}
where $U$ denotes the gated-delta state recurrence in Eq.~\eqref{eq:linear-attn}, and $\mathrm{Norm}_l$ is a per-layer RMSNorm applied token-wise to calibrate $H_s$ to the scale expected by layer~$l$'s write projections.

\paragraph{Removing Query-Side Short Convolutions in the Upper Half.}
We must also eliminate cross-position dependencies introduced by causal short convolutions. Modern linear-attention layers, including Mamba2~\citep{dao2024mamba2}, DeltaNet~\citep{yang2024deltanet}, Gated DeltaNet~\citep{yang2025gateddeltanet}, and KDA~\citep{kimiteam2025kimilinear}, apply a sequence-wise causal short convolution, typically with kernel size $K=4$, after query, key, and value projections. For queries, this takes the form
\begin{equation}
q_t^{(l)} = \mathrm{SiLU}\!\left(\sum_{i=0}^{K-1} w_i^{(l)} \odot W_Q^{(l)} x_{t-i}^{(l)}\right),
\label{eq:short-conv}
\end{equation}
where $w_i^{(l)}$ are channel-wise convolution weights. Short convolutions on the key and value branches do not obstruct early exit because they operate on the key and value projections of $\mathrm{Norm}_l(H_s)$ within $\phi_l$, and every position of $H_s$ is already computed by the lower half. In contrast, a query-side short convolution couples the final token's query at layer~$l$ to the preceding $K-1$ tokens' inputs at layer~$l$, widening the dependency window across depth and breaking single-token early exit in the upper half. HyBridge therefore removes only the query-side short convolution in upper-half linear layers, setting $q_t^{(l)} = W_Q^{(l)} x_t^{(l)}$, while preserving all key and value short convolutions and the entire lower-half architecture. Component ablations in Section~\ref{sec:exp-ablation} (Table~\ref{tab:ablation-components}) confirm that removing this convolution does not degrade quality and in fact slightly improves language modeling loss.

Combining these rules, for all $l \ge s$, layer~$l$'s cache---including both the final linear-attention state $S_T^{(l)}$ and its K/V short-convolution state---depends purely on lower-half representations, namely layer~$m$'s input $H_m$ and the split-point hidden state $H_s$,
\begin{equation}
\bigl(K^{(m)}, V^{(m)}\bigr) = F_m(H_m),\qquad
S_T^{(l)} = G_l(H_s)\quad \text{for } l \in \mathcal{R},\ l \ge s,
\label{eq:cache-dep}
\end{equation}
with zero dependence on intermediate-token hidden states above layer~$s$. During training, every layer still executes a full forward pass, and no stop-gradient is applied to either cache pathway. Gradients from all upper full-attention layers flow back into layer~$m$'s KV cache, while write gradients from all upper linear-attention layers flow directly back into $H_s$. As shown in Section~\ref{sec:exp-why}, both gradient pathways are essential to quality. Thus HyBridge is an end-to-end pretraining architecture rather than an inference-time approximation. Relative to Vanilla, HyBridge eliminates the upper-half full-attention KV projections and adds only one RMSNorm per rewritten linear layer, slightly reducing training FLOPs. Once trained, the network naturally develops a lower--upper division of labor in which long-range memory concentrates below the split point and upper-half prompt computation approaches pure cache construction.

\subsection{Why Share Full-Attention Caches but Rewrite Linear States}
\label{sec:method-theory}

The asymmetry between our two rules stems directly from their read--write mechanics. The bilinear readout of full attention permits read-side reparameterization to absorb cross-layer linear maps, whereas decaying linear attention performs an irreversible compression at write time whose discarded information cannot be restored at readout. The following two single-layer propositions formalize this distinction, with complete statements and proofs provided in Appendix~\ref{app:proofs}.

\begin{proposition}[Full-Attention Read-Side Absorbability]
\label{prop:full-absorb}
Suppose the keys and values required by target layer~$l$ are linear transformations of layer~$m$'s cached entries, namely $k_j^{(l)} = M k_j^{(m)}$ and $v_j^{(l)} = N v_j^{(m)}$ for all positions~$j$. Setting $W_Q' = M^\top W_Q^{(l)}$ and $W_O' = W_O^{(l)} N$ makes layer~$l$'s readout from layer~$m$'s cache identical to reading from its own cache.
\end{proposition}

By the identity $q^\top M k = (M^\top q)^\top k$, any linear discrepancy on the cache side shifts losslessly into the query and output projections. The cost of KV sharing therefore depends solely on the residual component of layer~$l$'s keys and values that lies outside the linear span of layer~$m$'s cache. Under joint training, layer~$m$'s KV cache aggregates gradients from every upper reading layer and is shaped into a shared representation well suited for downstream read-side projection.

\begin{proposition}[Impossibility of Linear-State Read-Side Compensation]
\label{prop:linear-imposs}
Without decay, where $S_T = \sum_t k_t v_t^\top$, linear-attention states are absorbable at the read side just as in Proposition~\ref{prop:full-absorb}. Once decay is introduced, however, even if two layers write identical keys $k_t$ and values $v_t$, whenever their decay rates differ there exist two input sequences that produce the same state $S_T^{(m)}$ yet distinct states $S_T^{(l)}$. Consequently, no transformation applied to $S_T^{(m)}$ at readout can recover $S_T^{(l)}$.
\end{proposition}

Unlike Proposition~\ref{prop:full-absorb}, Proposition~\ref{prop:linear-imposs} reflects an information-theoretic bottleneck. A fixed-size state must decide at write time how strongly to weight past positions. When two layers employ different decay dynamics, historical distinctions already forgotten or merged in $S^{(m)}$ are irretrievably lost, so neither linear nor arbitrary nonlinear readout mappings can reconstruct $S^{(l)}$. In Gated DeltaNet and KDA, delta erasure and input-dependent decay amplify these layer-specific differences even further. Because different depths require different forgetting timescales, directly sharing states forces layers into a single shared compression, whereas rewriting each layer's state from $H_s$ preserves layer-specific forgetting dynamics in full.

Our ablation in Section~\ref{sec:exp-ablation} directly confirms both propositions. When trained jointly from scratch, state sharing degrades loss markedly relative to Vanilla, whereas under state rewriting, sharing full-attention KV caches not only halves KV memory but slightly outperforms per-layer KV bridging from $H_s$.

\subsection{Inference Implementation}
\label{sec:method-sys}

Converting compute savings into serving speedups requires solving three systems challenges. 
First, existing inference engines assume every layer processes all tokens and owns an independent cache. 
Second, after skipping upper-half computation, the remaining operators are small and sequential, 
making CPU launch overhead a bottleneck. Third, early-exit prefill must interoperate seamlessly with 
prefix caching, chunked prefill, and CUDA graphs. To this end, we implement a HyBridge inference path in SGLang~\citep{zheng2024sglang} as follows.

\paragraph{Three-Stage Prefill.}
Each prefill pass executes in three stages. \emph{Stage~1} matches Vanilla, where the first $s$ layers process all $T$ prompt tokens, populate lower-half caches, and produce the split-point hidden state $H_s$. \emph{Stage~2} constructs upper-half caches without computing intermediate layer outputs. Shared full-attention layers require no writes and are skipped outright, while rewritten linear layers compute their write parameters from $H_s$ and recurse directly to final states $S_T^{(l)}$. \emph{Stage~3} passes only the final token of each request through the upper half, which is computationally identical to a single decode step. Linear layers read from their already-updated final states, and full-attention layers invoke the decode kernel against layer~$m$'s complete KV cache using absorbed MLA decoding. Upper-half prefill cost thus drops from $T$ tokens across $L - s$ layers to linear-layer state writing plus a single token across $L - s$ layers. With $s = L/2$, total prefill FLOPs approach half of Vanilla, yielding a theoretical speedup bound approaching $2\times$.

\paragraph{Cache Management.}
The KV-cache pool allocates storage only for unshared full-attention layers, cutting per-token KV memory by $50\%$ while leaving decode FLOPs unchanged. On prefix-cache hits, upper-half linear layers resume recurrence directly from cached final states. Chunked prefill executes the three-stage pipeline sequentially on each chunk.

\paragraph{Batched Cross-Layer State Writing.}
Stage~2 accounts for most of the remaining upper-half compute, and HyBridge's structure unlocks cross-layer parallelism unavailable to Vanilla. Whereas Vanilla's upper layers have strict sequential depth dependencies, every rewritten linear layer in HyBridge depends solely on the same $H_s$. We pre-allocate a contiguous buffer laid out along the head dimension so that each layer's write projection writes directly into its own column slice without extra concatenation copies. We then treat all rewritten heads as a single wider layer and fuse their causal short convolutions and chunked state recurrences into one batched kernel invocation. Further merging the per-layer write projections into one large GEMM proved slower in practice and was therefore omitted (Appendix~\ref{app:sys-breakdown}). Moreover, because Stage~2 requires no intermediate readouts, the recurrence kernel writes back only the final state, avoiding per-position output computation and memory traffic.

\paragraph{CUDA Graphs and Small-Operator Fusion.}
Once Stage~2 is batched, short-prompt latency becomes bounded by CPU kernel-launch overhead across the small Stage~3 operators. We capture the entire early-exit prefill path inside prefill CUDA graphs. Because the number of Stage~3 rows varies dynamically with the number of requests in a batch, we pad the final-token batch to a fixed row count, update sequence indices in fixed device memory outside the graph, and perform final-token gather and scatter inside the graph, enabling a single captured graph to serve arbitrary sequence-length and batch-size combinations. We further fuse adjacent small operators in Stage~3, including linear-layer state readout, shared-source multi-RMSNorm over $H_s$, and Mixture-of-Experts (MoE) routing. Detailed timing breakdowns and per-optimization gains appear in Appendix~\ref{app:sys-breakdown}.

Mathematically, early-exit prefill is strictly equivalent to a full forward pass, and measured numerical discrepancies match bf16 floating-point rounding noise from switching kernel paths (Appendix~\ref{app:equiv}). Requests that require outputs at non-final prompt positions, such as prompt log-probabilities, automatically fall back to the full forward pass.

\section{Experiments}
\label{sec:exp}

\subsection{Experimental Setup}
\label{sec:exp-setup}

\paragraph{Baseline and Model Architecture.}
We refer to the unmodified hybrid backbone as \textbf{Vanilla}. It shares the exact same layer layout, model width, MoE configuration, data order, and optimizer schedule as HyBridge, differing only in retaining per-layer independent cache writes and full prefill. Every model follows a 4-layer repeating hybrid MoE pattern consisting of 3 KDA layers followed by 1 No Positional Encoding (NoPE) MLA layer with output gating, each paired with an MoE feed-forward block. Full-attention layers adopt the NoPE design of Kimi Linear~\citep{kimiteam2025kimilinear} with low-rank compression on both queries and KV, while KDA layers use a causal short convolution of kernel size~4, full-rank channel-wise decay gates, and output gates. Each MoE block contains 128 routed experts with 8 activated per token using sigmoid routing, together with 1 shared SwiGLU expert. Input and output embeddings are untied.

\begin{table}[t]
    \centering
    \caption{Model configurations across four scales, where activated parameters exclude embeddings.}
    \label{tab:model-configs}
    \small
    \begin{tabular}{lcccccc}
        \toprule
        Model & Layers & Hidden & Total Params & Active Params & Upper KDA State Source & Upper MLA KV Source \\
        \midrule
        1B & 16 & 640  & 1.24B & 0.12B & $H_8$    & Layer~7  \\
        2B & 20 & 800  & 2.30B & 0.23B & $H_{10}$ & Layer~7  \\
        4B & 24 & 960  & 3.86B & 0.40B & $H_{12}$ & Layer~11 \\
        9B & 32 & 1280 & 8.89B & 0.95B & $H_{16}$ & Layer~15 \\
        \bottomrule
    \end{tabular}
\end{table}

By default, HyBridge sets the split point to $s = L/2$. All upper-half KDA layers rewrite their states from $H_s$, and all upper-half MLA layers share the KV cache of the last MLA layer prior to $s$ (Table~\ref{tab:model-configs}). This halves the KV cache on 1B, 4B, and 9B. On 2B with $s=10$, the last preceding MLA layer is layer~7, so 3 of the 5 MLA layers share its KV cache, yielding a $60\%$ KV reduction. Relative to Vanilla, HyBridge uses $0.6$--$0.9\%$ fewer training FLOPs and roughly $0.13\%$ fewer parameters.

\paragraph{Training Recipe and Evaluation Metrics.}
All Vanilla and HyBridge models are trained from scratch under identical data mixtures, sample orderings, and optimization schedules using Muon~\citep{jordan2024muon} with a $5\%$ linear warmup. Main scaling experiments in Section~\ref{sec:exp-quality} train to a fixed tokens-per-parameter ratio of $\mathrm{TPP}=200$. Ablation and analysis experiments in Sections~\ref{sec:exp-ablation} and~\ref{sec:exp-why} use the 1B architecture trained to $\mathrm{TPP} \approx 440$, corresponding to 90B tokens. Language modeling quality is tracked via training loss averaged over a 500-step sliding window, held-out text loss over 4,000 windows of 4,096 tokens drawn from an unseen data shard, and WikiText~\citep{merity2017wikitext} token perplexity (PPL). We report paired differences $\Delta$ relative to Vanilla, where negative values favor HyBridge. At 9B, we further evaluate general downstream tasks and long-context benchmarks. Additional training and evaluation details are provided in Appendix~\ref{app:train-eval}.

\subsection{Inference Speed}
\label{sec:exp-speed}

We benchmark 9B Vanilla and HyBridge in SGLang~\citep{zheng2024sglang} on a single GPU with prefill CUDA graphs and 16K chunked prefill enabled, using real prompts without shared prefixes, with full settings and tables in Appendix~\ref{app:speed}. We evaluate two regimes. The first measures single-request prefill latency against the theoretical FLOPs bound (Appendix~\ref{app:flops}). The second evaluates online serving under an equal KV-cache memory budget, where halving per-token KV doubles HyBridge's token capacity, tracking TTFT percentiles and throughput.

Under single-request prefill, measured speedups steadily approach the theoretical FLOPs ceiling as context length grows (Figure~\ref{fig:overview}(c)). On 9B, speedup rises from $1.67\times$ at 16K to $1.93\times$ at 256K and $1.95\times$ at 1M tokens, closely tracking theoretical FLOPs bounds of $1.78\times$, $1.95\times$, and $1.99\times$, respectively. On 1B, speedup similarly climbs from $1.46\times$ at 16K to $1.91\times$ at 1M. Speedup increases monotonically with sequence length because the remaining upper-half write projections, linear recurrences, and single-token forward pass scale only linearly with length and thus shrink relative to the quadratic lower-half attention at long contexts. As detailed in Appendix~\ref{app:speed}, single-step decode latency matches Vanilla up to 256K and becomes $5$--$14\%$ faster at 512K--1M due to halved KV read bandwidth.

\begin{figure}[t]
    \centering
    \includegraphics[width=\textwidth]{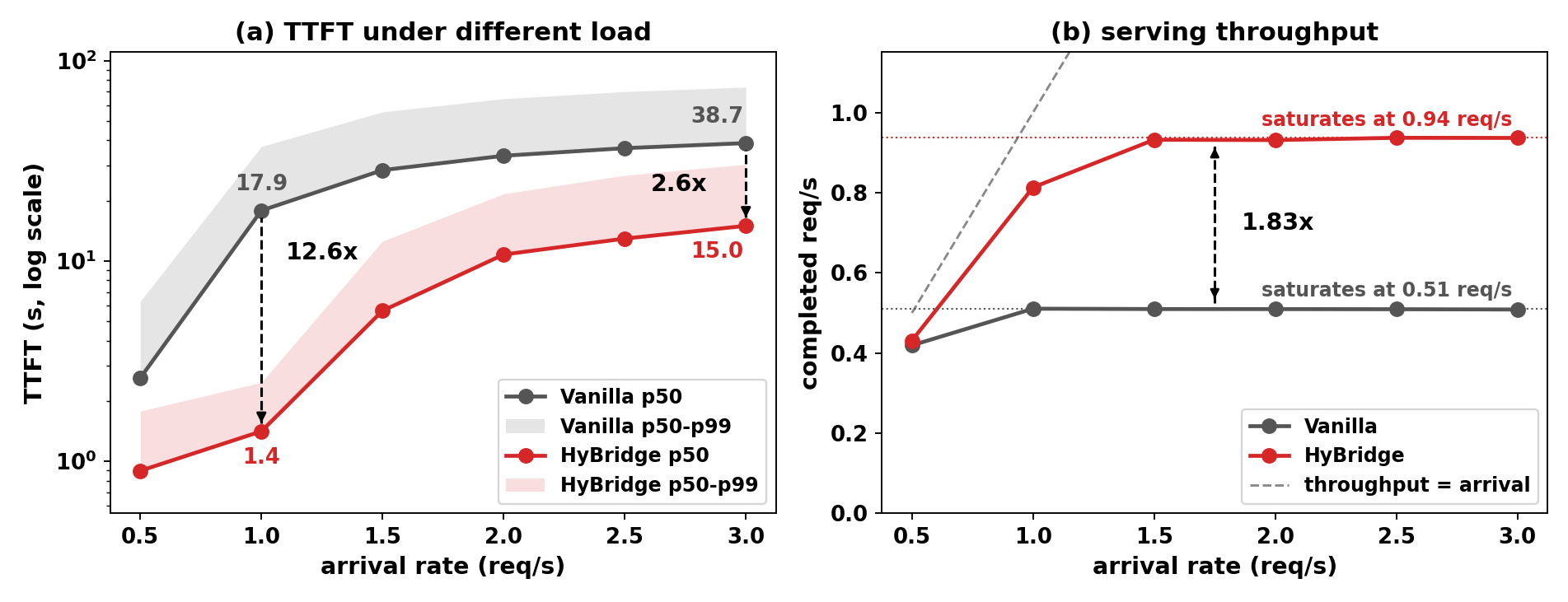}
    \caption{Online serving performance of the 9B model under an equal KV-memory budget with 64K input, 256-token output, and Poisson arrivals. (a)~TTFT versus request arrival rate. (b)~Completed requests per second.}
    \label{fig:online-serving}
\end{figure}

In online serving under an equal KV-memory budget with fixed 64K inputs and 256-token outputs across Poisson arrival rates (Figure~\ref{fig:online-serving}), doubled KV concurrency compounds with prefill acceleration to lift saturated throughput from $0.51$ to $0.94$~req/s, a $1.83\times$ gain (Figure~\ref{fig:online-serving}(b)). The latency gain is particularly pronounced in the regime where Vanilla saturates while HyBridge remains below capacity. At $1.0$~req/s, median TTFT drops from $17.9$~s to $1.4$~s. Consistent throughput and latency improvements also hold under 64-request 64K burst workloads and saturated prefill benchmarks (Appendix~\ref{app:speed}).

\subsection{Overall Quality and Scaling}
\label{sec:exp-quality}

\paragraph{HyBridge consistently saves 6--8\% pretraining compute from 1B to 9B.}
To verify that quality holds across parameter and compute scales, we train paired Vanilla and HyBridge ($s=L/2$) models at 1B, 2B, 4B, and 9B. Because training loss curves flatten with compute and raw loss gaps naturally narrow, we quantify gains via \textbf{compute efficiency}, defined as the compute ratio $C_{\mathrm{Vanilla}} / C_{\mathrm{HyBridge}}$ required to match the same training loss. Specifically, we fit a power law $L(t) = E + A t^{-k}$ to Vanilla's post-warmup curve, invert it to find step $t'$ where Vanilla matches HyBridge's loss at step $t$, reporting $t'/t$ as a lower bound on compute efficiency.

\begin{figure}[t]
    \centering
    \includegraphics[width=\textwidth]{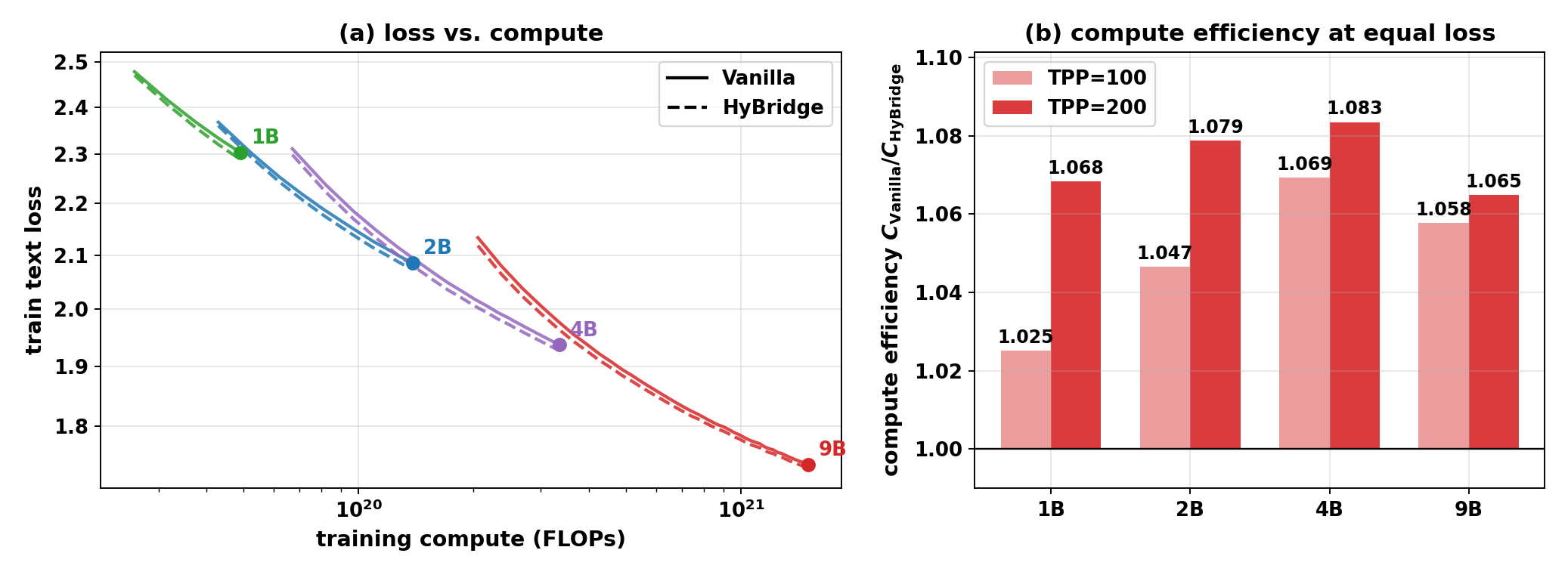}
    \caption{(a)~Training loss versus compute for Vanilla and HyBridge. (b)~Compute efficiency $C_{\mathrm{Vanilla}}/C_{\mathrm{HyBridge}}$.}
    \label{fig:scaling}
\end{figure}

At $\mathrm{TPP}=200$, compute efficiency remains consistently between $1.065\times$ and $1.083\times$ across all four scales, equivalent to saving $6$--$8\%$ pretraining compute at no additional FLOPs cost (Figure~\ref{fig:scaling}(b)). Across scales, the log--log loss curves of Vanilla and HyBridge run nearly parallel with no systematic degradation at larger sizes. Compute efficiency also rises monotonically over training steps, and both held-out loss and WikiText token PPL improve in lockstep with training loss. We additionally test an off-center split $s=8$ on 2B, whose compute efficiency drops to $1.044\times$, roughly half that of the midpoint split $s=10$ at $1.079\times$. This mirrors our 1B split-point ablation in Section~\ref{sec:exp-ablation} (Table~\ref{tab:ablation-split}).

\paragraph{Pretraining loss gains transfer effectively to general downstream benchmarks.}
To verify whether pretraining compute efficiency translates into downstream capability, we evaluate the 9B Vanilla and HyBridge checkpoints at $\mathrm{TPP}=200$ using \texttt{lm-evaluation-harness}~\citep{biderman2024lmeval} across 10 text benchmarks. These cover general knowledge on MMLU-Pro~\citep{wang2024mmlupro}, MMMLU~\citep{openai2024mmmlu}, and MMLU~\citep{hendrycks2021mmlu}, mathematics and reasoning on GSM8K~\citep{cobbe2021gsm8k}, Minerva Math~\citep{lewkowycz2022minerva}, and BBH~\citep{suzgun2023bbh}, coding on HumanEval+~\citep{chen2021humaneval,liu2023evalplus}, CRUXEval~\citep{gu2024cruxeval}, and MultiPL-E~\citep{cassano2023multiple}, and in-context retrieval within training length on RULER-4K~\citep{hsieh2024ruler}.

\begin{table}[t]
    \centering
    \caption{Downstream benchmark performance of 9B models at $\mathrm{TPP}=200$.}
    \label{tab:downstream-9b}
    \scriptsize
    \setlength{\tabcolsep}{3.5pt}
    \begin{tabular}{lccccccccccc}
        \toprule
        Model & MMLU-Pro & MMMLU & MMLU & GSM8K & Minerva & BBH & HEval+ & CRUXEval & MultiPL-E & RULER-4K & Avg \\
        \midrule
        Vanilla  & 23.09 & \textbf{41.80} & \textbf{51.25} & 31.54 & 14.36 & 34.33 & \textbf{26.22} & 22.19 & \textbf{21.33} & 75.58 & 34.17 \\
        \textbf{HyBridge} & \textbf{26.19} & 41.00 & 50.19 & \textbf{32.83} & \textbf{15.78} & \textbf{35.94} & 25.00 & \textbf{24.00} & 20.23 & \textbf{76.94} & \textbf{34.81} \\
        \bottomrule
    \end{tabular}
\end{table}

As reported in Table~\ref{tab:downstream-9b}, HyBridge achieves an average score of $34.81$ versus $34.17$ for Vanilla, alongside lower held-out text loss ($1.7594$ vs.\ $1.7650$) and lower WikiText token PPL ($9.88$ vs.\ $9.96$). Gains concentrate on tasks requiring multi-step reasoning, code understanding, and long-range retrieval, including MMLU-Pro, CRUXEval, BBH, Minerva, GSM8K, and RULER-4K. This confirms that cross-layer KV sharing does not impair complex reasoning or coding, and pretraining gains transfer cleanly to downstream tasks.

\paragraph{Halving the KV cache does not impair long-context memory.}
A natural concern is that halving full-attention KV caches and forcing all upper full-attention layers to read from a single pre-split layer could bottleneck long-range recall at extended sequence lengths. To test this, we continue pretraining both 9B checkpoints from $\mathrm{TPP}=200$ for roughly 20B tokens on 32K sequences under identical recipes (Appendix~\ref{app:longctx}), and evaluate RULER~\citep{hsieh2024ruler} and position-bucketed negative log-likelihood (NLL) on 32K documents.

\begin{table}[t]
    \centering
    \caption{RULER scores of 9B models after long-context pretraining.}
    \label{tab:ruler-9b}
    \small
    \begin{tabular}{lccccccc}
        \toprule
        Model & 4K & 8K & 16K & 32K & 64K & 128K & Avg \\
        \midrule
        Vanilla           & 84.0 & 81.3 & 77.2 & 72.0 & 55.6 & 42.5 & 68.8 \\
        \textbf{HyBridge} & 83.5 & 79.2 & 76.6 & 71.1 & \textbf{63.4} & \textbf{52.9} & \textbf{71.1} \\
        \bottomrule
    \end{tabular}
\end{table}

\begin{table}[t]
    \centering
    \caption{Position-bucketed NLL on 32K held-out documents after long-context  pretraining.}
    \label{tab:bucket-nll}
    \footnotesize
    \setlength{\tabcolsep}{4.5pt}
    \begin{tabular}{lccccccccc}
        \toprule
        Model & [0,128) & [128,256) & [256,512) & [512,1K) & [1K,2K) & [2K,4K) & [4K,8K) & [8K,16K) & [16K,32K) \\
        \midrule
        Vanilla  & 1.519 & 1.029 & 0.942 & 0.827 & 0.753 & 0.695 & 0.629 & 0.583 & 0.540 \\
        HyBridge & 1.516 & 1.025 & 0.940 & 0.824 & 0.751 & 0.694 & 0.628 & 0.583 & 0.541 \\
        \bottomrule
    \end{tabular}
\end{table}

The results dispel this concern. First, Table~\ref{tab:bucket-nll} shows that position-bucketed NLL decreases monotonically out to 32K for both models, with per-bucket differences never exceeding $0.004$. Sharing mid-network KV thus does not limit full-context utilization. Second, on RULER (Table~\ref{tab:ruler-9b}), HyBridge stays close to Vanilla across the 4K--32K training regime and substantially outperforms it when extrapolating to 64K and 128K, leading by $7.8$ and $10.4$ points, respectively, raising the overall average from $68.8$ to $71.1$. This stronger extrapolation robustness may stem from the fact that once lower-half representations are calibrated on 32K contexts, having all upper full-attention layers read a single mid-network NoPE MLA cache curtails the layer-by-layer accumulation of distribution shift that occurs when deep layers independently rewrite their KV caches. Further subtask analysis is provided in Appendix~\ref{app:longctx}.

\subsection{Ablations and Generalization}
\label{sec:exp-ablation}

\paragraph{Shared KV with rewritten states is the optimal design point.}
To isolate the individual effects of full-attention KV construction and linear-attention state construction, we conduct a $2 \times 2$ ablation on 1B at fixed split $s=8$. Upper MLA layers either share layer~7's KV cache or project independent bridged KV from $H_8$, while upper KDA layers either share the state of layer~6, the last pre-split KDA layer, or rewrite their own states from $H_8$. Here, shared KV with shared state corresponds to extending CLA~/~YOCO, while shared KV with rewritten state is HyBridge.

\begin{table}[t]
    \centering
    \begin{minipage}[t]{0.46\textwidth}
        \centering
        \caption{$2 \times 2$ ablation of KV and linear-state construction. Cells report held-out text $\Delta$ / WikiText token PPL.}
        \label{tab:ablation-2x2}
        \footnotesize
        \setlength{\tabcolsep}{3.5pt}
        \begin{tabular}{lcc}
            \toprule
            & Shared KV & Bridged KV \\
            \midrule
            Shared state    & $+0.0062$ / $16.60$ & $+0.0040$ / $16.57$ \\
            Rewritten state & $\bm{-0.0138}$ / $\bm{16.23}$ & $-0.0122$ / $16.29$ \\
            \bottomrule
        \end{tabular}
    \end{minipage}
    \hfill
    \begin{minipage}[t]{0.52\textwidth}
        \centering
        \caption{Split-point ablation on 1B model. Vanilla WikiText PPL is $16.54$.}
        \label{tab:ablation-split}
        \footnotesize
        \setlength{\tabcolsep}{3pt}
        \begin{tabular}{lcccc}
            \toprule
            Split & Held-out $\Delta$ & WikiText PPL & 256K Speedup & KV Saved \\
            \midrule
            $s=4$           & $+0.0097$ & $16.68$ & $2.90\times$ & $75\%$ \\
            $\bm{s=8}$  & $\bm{-0.0138}$ & $\bm{16.23}$ & $\bm{1.82\times}$ & $\bm{50\%}$ \\
            $s=12$          & $-0.0037$ & $16.46$ & $1.25\times$ & $25\%$ \\
            \bottomrule
        \end{tabular}
    \end{minipage}
\end{table}

Table~\ref{tab:ablation-2x2} shows that both state-sharing configurations underperform Vanilla, whereas both state-rewriting configurations clearly beat the baseline. The choice of state strategy accounts for a loss gap of roughly $0.018$, an order of magnitude larger than the $\approx 0.002$ difference between KV strategies, directly validating Proposition~\ref{prop:linear-imposs}. Given rewritten states, sharing KV not only halves KV memory but slightly outperforms independent KV bridging, aligning with the read-side absorbability of Proposition~\ref{prop:full-absorb}.

\paragraph{The midpoint split ($s = L/2$) balances quality and speedup best.}
The split point $s$ governs how many lower layers process the full sequence, trading off prefill savings against lower-half representation capacity. On 1B, we evaluate $s \in \{4, 8, 12\}$ by always rewriting upper KDA states from $H_s$ and sharing the last pre-split MLA KV cache, and measure paired 256K single-request speedups under the Section~\ref{sec:exp-speed} protocol (Table~\ref{tab:ablation-split}). Splitting at the midpoint ($s=8$) delivers the best quality. Splitting too early at $s=4$ reaches $2.90\times$ speedup and $75\%$ KV reduction, but leaves only 3 KDA layers and 1 MLA layer below the split, hurting loss relative to Vanilla. Splitting deeper at $s=12$ still beats Vanilla, yet diminishes both speedup and quality gains, consistent with $s=8$ trailing $s=10$ on 2B in Section~\ref{sec:exp-quality}.

\paragraph{Removing query-side short convolutions is slightly beneficial, and state rewriting must draw from $H_s$.}
Starting from 1B HyBridge at $s=8$, we perturb one component at a time. Specifically, we test sharing a single bridge RMSNorm across all rewritten layers, keeping the query-side short convolution in upper linear layers, and shifting the KDA write source to shallower states $H_7$ or $H_6$ while keeping MLA KV shared from layer~7.

\begin{table}[t]
    \centering
    \begin{minipage}[t]{0.49\textwidth}
        \centering
        \caption{Single-component ablations on 1B model.}
        \label{tab:ablation-components}
        \footnotesize
        \setlength{\tabcolsep}{4.5pt}
        \begin{tabular}{lcc}
            \toprule
            Variant & Held-out $\Delta$ & WikiText PPL \\
            \midrule
            \textbf{HyBridge}            & $\bm{-0.0138}$ & $\bm{16.23}$ \\
            Shared bridge norm           & $-0.0137$ & $16.26$ \\
            Keep query short conv        & $-0.0115$ & $16.28$ \\
            KDA write from $H_7$         & $-0.0080$ & $16.36$ \\
            KDA write from $H_6$         & $-0.0078$ & $16.30$ \\
            \bottomrule
        \end{tabular}
    \end{minipage}
    \hfill
    \begin{minipage}[t]{0.48\textwidth}
        \centering
        \caption{Paired comparison of Vanilla and HyBridge on a 1B Gated DeltaNet (GDN)~\citep{yang2025gateddeltanet} backbone.}
        \label{tab:ablation-gdn}
        \footnotesize
        \setlength{\tabcolsep}{4pt}
        \begin{tabular}{lccc}
            \toprule
            Model & Train Loss & Held-out Loss & WikiText PPL \\
            \midrule
            GDN Vanilla           & $2.120$ & $2.1891$ & $16.53$ \\
            \textbf{GDN HyBridge} & $\bm{2.111}$ & $\bm{2.1802}$ & $\bm{16.38}$ \\
            \bottomrule
        \end{tabular}
    \end{minipage}
\end{table}

Table~\ref{tab:ablation-components} shows that per-layer versus shared bridge norms behave almost identically, ruling out extra normalization parameters as the driver of gains. In contrast, retaining the upper-half query short convolution not only breaks single-token early exit but also slightly worsens loss. Shifting the KDA write source back to $H_7$ or $H_6$ roughly halves the held-out gain, indicating that upper-half state rewriting relies strongly on the richest available lower-half representation at the split point.

\paragraph{Shared KV with rewritten states generalizes to Gated DeltaNet.}
While our main experiments use KDA with channel-wise decay, Proposition~\ref{prop:linear-imposs} does not depend on decay granularity and applies equally to Gated DeltaNet (GDN)~\citep{yang2025gateddeltanet} with per-head scalar decay. Replacing all linear layers in the 1B configuration with GDN and training paired GDN Vanilla and GDN HyBridge models (Table~\ref{tab:ablation-gdn}), GDN HyBridge consistently outperforms GDN Vanilla in training loss, held-out text loss, and WikiText token PPL while halving KV memory at equal training FLOPs. Held-out position-bucketed deltas are negative across all buckets, and step-5,000 held-out and public metrics follow the same trend, confirming that our design criterion transfers reliably across linear-attention families.

\paragraph{HyBridge scales to a 32B-A4B model.}
To test whether HyBridge scales to larger parameter counts and distinct architectural configurations, we conduct a paired pretraining comparison on a 48-layer 32B-A4B model (32B total and 4B active parameters) with hidden size $2{,}048$, following the same 3:1 KDA-to-MLA layer pattern. In addition to the hybrid linear-attention backbone, this architecture incorporates the gated residual design of Qwen3.8-Next~\citep{qwenteam2026qwen38next} and Engram~\citep{cheng2026engram}. Following the same midpoint rule at $s = L/2 = 24$, all upper KDA layers rewrite their states from $H_{24}$ while all upper MLA layers share the KV cache of layer~23, cutting KV memory in half. Both Vanilla and HyBridge are trained under the same data recipe as our 1B--9B models for 268B tokens.

Over the final 500-step window, HyBridge reaches a training loss of $1.53805$ compared with $1.54716$ for Vanilla. Under the same power-law inversion protocol as Section~\ref{sec:exp-quality}, this corresponds to a compute efficiency of $1.071\times$ in the final window, rising steadily from $1.068\times$ to $1.071\times$ across the final four consecutive 500-step windows, consistent with the monotonic upward trajectory observed from 1B to 9B. Omitting the upper MLA KV projections also lowers per-step GPU time by roughly $2.2\%$ and increases per-GPU token throughput by roughly $2.3\%$. On the same 10 downstream text benchmarks evaluated in Table~\ref{tab:downstream-9b}, HyBridge achieves a higher average score than Vanilla at $47.86$ versus $47.22$ (Table~\ref{tab:downstream-32b}). These results confirm that HyBridge scales cleanly to 32B with additional components and delivers consistent gains even in early pretraining.

\begin{table}[t]
    \centering
    \caption{Downstream benchmark performance of 32B-A4B models.}
    \label{tab:downstream-32b}
    \scriptsize
    \setlength{\tabcolsep}{3.5pt}
    \begin{tabular}{lccccccccccc}
        \toprule
        Model & MMLU-Pro & MMMLU & MMLU & GSM8K & Minerva & BBH & HEval+ & CRUXEval & MultiPL-E & RULER-4K & Avg \\
        \midrule
        Vanilla  & 37.39 & 52.53 & \textbf{63.15} & \textbf{54.21} & 26.24 & 48.44 & \textbf{33.54} & 35.62 & 35.78 & 85.27 & 47.22 \\
        \textbf{HyBridge} & \textbf{39.43} & \textbf{53.04} & 63.13 & 52.84 & \textbf{27.02} & \textbf{50.08} & 32.32 & \textbf{39.63} & \textbf{35.86} & \textbf{85.29} & \textbf{47.86} \\
        \bottomrule
    \end{tabular}
\end{table}

\subsection{Where Do the Quality Gains Come From?}
\label{sec:exp-why}

A striking result above is that tying all upper-half caches to $H_s$ yields \emph{lower} loss than Vanilla across every scale. To uncover the mechanism behind this improvement, we dissect the roles of forward cross-layer access, backward gradient flow, and joint training from scratch.

\begin{figure}[t]
    \centering
    \includegraphics[width=\textwidth]{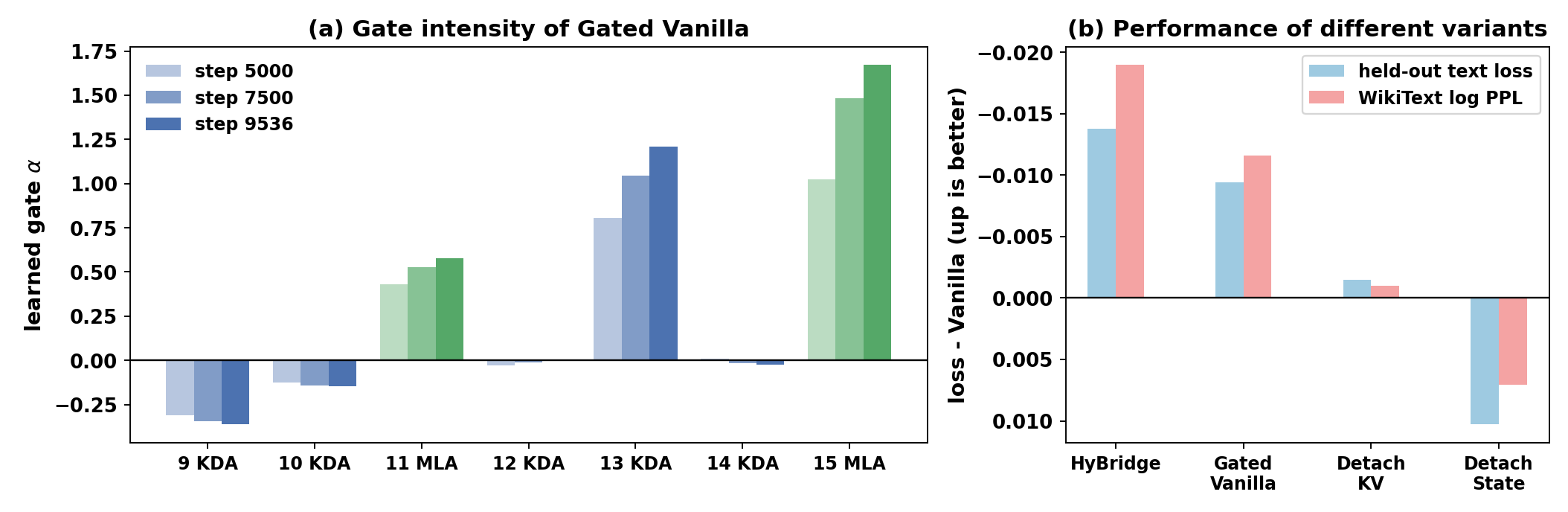}
    \caption{(a)~Learned gate values $\alpha$ for upper-half target layers in Gated Vanilla, with MLA in green and KDA in blue. (b)~Held-out text loss and WikiText log-PPL differences relative to Vanilla.}
    \label{fig:why}
\end{figure}

\paragraph{Cross-Layer Information Shortcuts and Backward Deep Supervision.}
We construct a \textbf{Gated Vanilla} control that leaves every layer's original input intact and adds only a learnable scalar gate $\alpha$ initialized to $0$ at each upper-half cache write input, covering both full-attention KV inputs and linear-layer write inputs. The write input becomes $\mathrm{norm}_l(H_l) + \alpha \cdot \mathrm{Norm}_l(H_s)$, where $\mathrm{norm}_l$ is layer~$l$'s original input RMSNorm, allowing the network to read $H_s$ selectively if helpful. During training, $|\alpha|$ grows steadily on key layers (Figure~\ref{fig:why}(a)), with both upper full-attention layers and deep linear layers learning gate magnitudes comparable to their native inputs. Gated Vanilla reaches a held-out text $\Delta$ of $-0.0094$ and WikiText token PPL of $16.35$, capturing roughly $70\%$ of HyBridge's total gain. Thus deep cache writers in a standard backbone already benefit from direct access to the mid-network representation $H_s$, echoing Table~\ref{tab:ablation-components} where shifting the write source earlier than $H_s$ halves the gain.

Forward shortcuts alone, however, do not explain the remaining $\approx 30\%$ gain, nor why sharing KV slightly outperforms independent KV bridging from $H_s$ (Section~\ref{sec:exp-ablation}). The decisive difference lies in backpropagation. HyBridge routes cache-read and cache-write gradients from upper layers directly into the lower half, bypassing intermediate layers. Specifically, shared KV aggregates gradients from all upper full-attention layers into layer~$m$, and state rewriting delivers write gradients from all upper linear layers straight to $H_s$. This deep-supervision gradient shortcut encourages the lower half to learn versatile representations well suited for cross-layer reuse, amplifying the quality gain.

\paragraph{Necessity of Gradient Co-Adaptation.}
To test whether lower-half representations are inherently reusable or actively shaped by upper-half cache gradients during joint training, we preserve HyBridge's exact forward graph while selectively blocking the two cross-split cache gradient paths. \textbf{Detach KV} applies stop-gradient whenever upper full-attention layers read layer~$m$'s KV cache, so layer~$m$'s KV receives only its own gradient. \textbf{Detach State} feeds a stop-gradient copy of $H_s$ to all upper rewritten linear layers except layer~$s$ itself, whose native input is already $H_s$, while keeping shared KV gradients intact. Main residual-stream gradients remain unobstructed in both controls.

As shown in Figure~\ref{fig:why}(b), blocking either cache gradient path eliminates HyBridge's advantage. Detach KV reverts essentially to Vanilla parity, while Detach State falls markedly below Vanilla on both held-out loss and WikiText PPL. A complementary test corroborates this finding. Converting a Vanilla checkpoint to HyBridge mid-training at step~5,000 and continuing to step~9,536 degrades held-out text $\Delta$ to $+0.0114$. Hence HyBridge's quality relies on co-adaptation between the two halves mediated by cache gradients during joint pretraining from scratch, rather than forward connectivity alone or post-hoc conversion.

\section{Conclusion}
\label{sec:conclusion}

We introduced \textbf{HyBridge} to address the long-context prefill bottleneck of hybrid linear-attention LLMs. Past a chosen depth split point, upper full-attention layers share the KV cache of the last full-attention layer before the split, while upper linear-attention layers independently rewrite their states from the split-point hidden representation. Grounded in the mechanistic asymmetry between bilinear full-attention readout and irreversible decaying linear compression, HyBridge enables mathematically exact early-exit prefill while halving KV-cache memory at zero extra training FLOPs. Paired with a three-stage SGLang inference engine featuring cross-layer batched state recurrence and prefill CUDA graphs, HyBridge achieves $1.065$--$1.083\times$ pretraining compute efficiency across 1B--9B scales, up to $1.95\times$ long-context prefill speedup, and $1.83\times$ online serving throughput under equal KV memory, while matching or surpassing Vanilla on 9B downstream benchmarks and 32K continual-pretraining long-context evaluations, and scaling cleanly to a 32B model.

{\footnotesize
\setlength{\bibsep}{2pt plus 0.3pt}
\bibliography{youtu_bib}
}

\clearpage
\appendix
\setcounter{figure}{0}
\setcounter{table}{0}
\renewcommand{\thefigure}{A\arabic{figure}}
\renewcommand{\thetable}{A\arabic{table}}
\section{Theoretical Prefill FLOPs}
\label{app:flops}

This section details the theoretical speedup bounds reported in Figure~\ref{fig:overview}(c) and Section~\ref{sec:exp-speed}. We count FLOPs for all matrix multiplications, full attention, and linear-attention state recurrences during a single prefill pass, accounting only for activated experts per token in MoE layers. Vanilla processes all $T$ tokens in every layer. HyBridge likewise processes all $T$ tokens through the lower half, while in the upper half it counts only the write projections and state recurrences of rewritten linear layers over $T$ tokens plus a single-token full pass for the final prompt token. The speedup bound is the ratio of Vanilla to HyBridge FLOPs (Table~\ref{tab:app-flops}).

\begin{table}[htbp]
    \centering
    \caption{Theoretical prefill FLOPs and speedup bounds at $s = L/2$ for 1B and 9B models.}
    \label{tab:app-flops}
    \small
    \begin{tabular}{lcccccc}
        \toprule
        Length & 1B Vanilla & 1B HyBridge & 1B Bound & 9B Vanilla & 9B HyBridge & 9B Bound \\
        \midrule
        4K   & 1.23T & 0.71T & $1.72\times$ & 8.75T  & 5.03T  & $1.74\times$ \\
        16K  & 6.99T & 3.89T & $1.80\times$ & 43.3T  & 24.2T  & $1.78\times$ \\
        32K  & 19.5T & 10.5T & $1.85\times$ & 108.5T & 59.5T  & $1.82\times$ \\
        64K  & 61.0T & 32.1T & $1.90\times$ & 305.0T & 162.9T & $1.87\times$ \\
        128K & 209.9T & 108.1T & $1.94\times$ & 961.8T & 501.8T & $1.92\times$ \\
        256K & 772T  & 392T  & $1.97\times$ & 3.33P  & 1.71P  & $1.95\times$ \\
        1M   & 11.5P & 5.79P & $1.99\times$ & 47.1P  & 23.7P  & $1.99\times$ \\
        \bottomrule
    \end{tabular}
\end{table}

As context length increases, quadratic attention costs split evenly between the lower and upper halves, whereas the remaining upper-half write and recurrence terms grow only linearly with length. Consequently, the theoretical bound rises from roughly $1.7\times$ on short prompts toward $2\times$ at $s = L/2$. The same accounting yields bounds of $2.7$--$3.9\times$ for $s=4$ and $1.27$--$1.33\times$ for $s=12$ (Table~\ref{tab:ablation-split}).

\section{Inference Implementation and Timing Breakdown}
\label{app:sys-breakdown}

We supplement Section~\ref{sec:method-sys} with implementation details and a 1B breakdown of GPU kernel execution time and per-optimization gains.

\paragraph{Cross-Layer Batched Writing and Graph Padding.}
In Stage~2, all rewritten upper-half linear-attention heads, totaling 48 heads on 1B, are laid out contiguously along the head dimension so a single kernel fuses causal short convolutions and chunked state recurrences, updating each layer's state in place through a stacked memory view without extra tensor copies. In Stage~3, the final-token batch is uniformly padded to 64 rows so a single prefill CUDA graph serves arbitrary request counts. Batches exceeding 64 requests automatically fall back to the non-graph early-exit path.

\paragraph{GPU Time Breakdown.}
Table~\ref{tab:app-gpu-time} reports pure GPU kernel execution time, excluding CPU scheduling and launch overhead, for 1B at 16K single-request prefill alongside the same-split bridged-KV and rewritten-state variant. Both models spend virtually identical time in the lower 8 layers, while HyBridge compresses the upper 8 layers from $20.56$~ms to $4.55$~ms. This upper-half time comprises roughly $1.75$~ms for state recurrence, $0.52$~ms for write-projection GEMMs running at about $650$~TFLOP/s near compute bound, $0.34$~ms for short convolutions, and $1.1$~ms for the Stage~3 single-token forward pass. Pure GPU speedup of $1.66\times$ exceeds the end-to-end 16K speedup of $1.46\times$ (Figure~\ref{fig:overview}(c)) due to fixed scheduling and CPU overhead at short lengths.

\begin{table}[htbp]
    \centering
    \caption{Pure GPU kernel time breakdown on 1B at 16K single-request prefill.}
    \label{tab:app-gpu-time}
    \small
    \begin{tabular}{lcccc}
        \toprule
        Model & Total (ms) & Lower 8 Layers (ms) & Upper 8 Layers (ms) & GPU Speedup \\
        \midrule
        Vanilla & $40.27$ & $19.71$ & $20.56$ & --- \\
        \textbf{HyBridge} & $\bm{24.31}$ & $19.76$ & $\bm{4.55}$ & $\bm{1.66\times}$ \\
        Bridged KV, rewritten state & $24.45$ & $19.81$ & $4.64$ & $1.65\times$ \\
        \bottomrule
    \end{tabular}
\end{table}

\paragraph{Per-Optimization Gains.}
Table~\ref{tab:app-opts} summarizes the standalone benefit of each systems optimization in Section~\ref{sec:method-sys} under the same 1B 16K configuration. Both the pipelined state-recurrence kernel and fused Stage~3 readout are bit-identical to their unfused references. For Stage~2 write projections, because individual per-layer GEMMs are already near compute bound, merging them into one concatenated GEMM added roughly $0.55$~ms of overhead in practice and was therefore not adopted.

\begin{table}[htbp]
    \centering
    \caption{Standalone gains of individual systems optimizations in SGLang on 1B at 16K prefill.}
    \label{tab:app-opts}
    \footnotesize
    \setlength{\tabcolsep}{4.5pt}
    \begin{tabular}{lll}
        \toprule
        Optimization & Target Bottleneck & Measured Gain \\
        \midrule
        Prefill CUDA graph & $\approx 1{,}150$ kernels/prefill, $\approx 50$~ms CPU launch & Eliminates CPU launch overhead \\
        State-recurrence kernel pipelining & Under-saturated memory bandwidth & $430 \rightarrow 343~\mu$s \\
        Stage~3 linear readout fusion & Fragmented small kernels for final-token read & $210 \rightarrow 128~\mu$s / layer \\
        Shared-source multi-RMSNorm fusion & Redundant RMS computation on $H_s$ & $0.137 \rightarrow 0.038$~ms \\
        Stage~3 MoE routing fusion & Multiple small routing kernels & $372 \rightarrow 292$ kernels \\
        \bottomrule
    \end{tabular}
\end{table}

\section{Full Speed Evaluation Setup and Results}
\label{app:speed}

\paragraph{Environment and Protocol.}
All speed benchmarks run on a single GPU using SGLang with tensor parallelism (TP1) and expert parallelism (EP1), enabling prefill CUDA graphs, 16K chunked prefill, and a 1.1M maximum context limit. Prompts are drawn from held-out documents with no shared prefixes, and single-request benchmarks take the best of two runs at each length. Because inference latency depends purely on model topology rather than converged weights, timing runs are independent of final training checkpoints. To disentangle architectural changes from early exit itself, 9B single-request benchmarks over 16K--256K also report HyBridge with early exit disabled, referred to as \emph{standard prefill}.

\paragraph{9B and 1B Single-Request Latency.}
Tables~\ref{tab:app-9b-single} and~\ref{tab:app-1b-single} detail single-request prefill and decode latency. With early exit disabled, HyBridge runs $1$--$8\%$ slower than Vanilla because each rewritten layer applies its bridge RMSNorm separately over $H_s$ along the standard forward path without early exit's fused multi-RMSNorm, and shared target layers still write back to source slots. This confirms that end-to-end speedups arise entirely from split-point early exit and its companion kernels. Single-step decode latency remains within $3\%$ of Vanilla up to 256K and becomes $5$--$14\%$ faster at 512K and 1M because halved KV caches cut decode memory-read volume in half.

\begin{table}[htbp]
    \centering
    \caption{9B single-request prefill and decode latency on a single GPU.}
    \label{tab:app-9b-single}
    \footnotesize
    \setlength{\tabcolsep}{4pt}
    \begin{tabular}{lccccc}
        \toprule
        Length & Vanilla (ms) & HyBridge Std.\ (ms) & HyBridge Early-Exit (ms) & Speedup & Decode ms/step (Van.\ / HyB.) \\
        \midrule
        16K  & $226.7$   & $244.7$  & $135.6$   & $\bm{1.67\times}$ & $5.79$ / $5.93$ \\
        32K  & $573.7$   & $599.9$  & $325.6$   & $\bm{1.76\times}$ & $5.87$ / $5.99$ \\
        64K  & $1{,}635$ & $1{,}697$ & $897.8$  & $\bm{1.82\times}$ & $5.92$ / $5.98$ \\
        128K & $5{,}273$ & $5{,}328$ & $2{,}776$ & $\bm{1.90\times}$ & $6.00$ / $6.16$ \\
        256K & $18{,}259$ & $18{,}427$ & $9{,}475$ & $\bm{1.93\times}$ & $6.41$ / $6.41$ \\
        512K & $66{,}616$ & ---      & $34{,}390$ & $\bm{1.94\times}$ & $8.07$ / $6.94$ \\
        1M   & $256{,}027$ & ---    & $131{,}447$ & $\bm{1.95\times}$ & $8.71$ / $8.27$ \\
        \bottomrule
    \end{tabular}
\end{table}

\begin{table}[htbp]
    \centering
    \begin{minipage}[t]{0.42\textwidth}
        \centering
        \caption{1B single-request prefill latency on a single GPU.}
        \label{tab:app-1b-single}
        \footnotesize
        \setlength{\tabcolsep}{3.5pt}
        \begin{tabular}{lccc}
            \toprule
            Length & Vanilla (ms) & HyBridge (ms) & Speedup \\
            \midrule
            16K  & $54.7$    & $37.5$    & $\bm{1.46\times}$ \\
            32K  & $118.8$   & $78.3$    & $\bm{1.52\times}$ \\
            64K  & $291.5$   & $182.2$   & $\bm{1.60\times}$ \\
            128K & $826.0$   & $480.1$   & $\bm{1.72\times}$ \\
            256K & $2{,}645$ & $1{,}451$ & $\bm{1.82\times}$ \\
            512K & $9{,}295$ & $4{,}943$ & $\bm{1.88\times}$ \\
            1M   & $34{,}974$ & $18{,}357$ & $\bm{1.91\times}$ \\
            \bottomrule
        \end{tabular}
    \end{minipage}
    \hfill
    \begin{minipage}[t]{0.55\textwidth}
        \centering
        \caption{9B equal-KV online serving across 48 paired Poisson requests at 64K input and 256 output, shown as Vanilla / HyBridge.}
        \label{tab:app-9b-online}
        \footnotesize
        \setlength{\tabcolsep}{3pt}
        \begin{tabular}{lcccc}
            \toprule
            Rate & Req/s & TTFT p50 (s) & TTFT p99 (s) & E2E p50 (s) \\
            \midrule
            0.5 & $0.42$ / $0.43$ & $2.61$ / $\bm{0.90}$  & $6.29$ / $\bm{1.78}$  & $11.46$ / $\bm{3.59}$ \\
            1.0 & $0.51$ / $0.81$ & $17.85$ / $\bm{1.41}$ & $37.24$ / $\bm{2.48}$ & $29.18$ / $\bm{9.91}$ \\
            1.5 & $0.51$ / $0.93$ & $28.39$ / $\bm{5.64}$ & $55.46$ / $\bm{12.56}$ & $37.07$ / $\bm{16.71}$ \\
            2.0 & $0.51$ / $0.93$ & $33.49$ / $\bm{10.77}$ & $64.52$ / $\bm{21.63}$ & $43.18$ / $\bm{19.83}$ \\
            3.0 & $0.51$ / $0.94$ & $38.74$ / $\bm{14.98}$ & $73.73$ / $\bm{30.36}$ & $49.89$ / $\bm{24.40}$ \\
            \bottomrule
        \end{tabular}
    \end{minipage}
\end{table}

\paragraph{9B Equal-KV Online Serving and Burst Workload.}
Under an equal KV-memory budget, Vanilla and HyBridge hold KV pools of 540K and 1,080K tokens, respectively. Table~\ref{tab:app-9b-online} reports 48 paired Poisson requests at 64K input and 256-token output. Vanilla saturates past $0.5$~req/s, roughly $33$K input tok/s, whereas HyBridge scales to $1.0$--$1.5$~req/s, roughly $61$K input tok/s. Table~\ref{tab:app-9b-burst} evaluates a simultaneous burst of 64 requests of length 64K. At both output lengths, total makespan drops by $1.84\times$ and mean and p99 TTFT are nearly halved. Because single-request 64K decode latency is unchanged at $5.92$ vs.\ $5.98$~ms/step, the $14$--$16\%$ higher mean time per output token (TPOT) does not indicate slower decoding. Rather, it reflects the expected trade-off from doubled concurrency under equal KV memory, where larger decode batches trade a modest per-token latency increase for $1.84\times$ batch throughput and nearly halved end-to-end latency.

\begin{table}[htbp]
    \centering
    \caption{9B burst workload with 64 simultaneous 64K-token requests, shown as Vanilla $\rightarrow$ HyBridge.}
    \label{tab:app-9b-burst}
    \small
    \begin{tabular}{lcccc}
        \toprule
        Output Len & Makespan (s) & Mean TTFT (s) & p99 TTFT (s) & Mean TPOT (ms) \\
        \midrule
        64  & $110.3 \rightarrow \mathbf{59.9}$ ($1.84\times$) & $55.6 \rightarrow \mathbf{30.1}$ & $109.7 \rightarrow \mathbf{59.2}$ & $101.5 \rightarrow 117.3$ \\
        256 & $125.7 \rightarrow \mathbf{68.5}$ ($1.84\times$) & $62.4 \rightarrow \mathbf{33.3}$ & $123.1 \rightarrow \mathbf{65.7}$ & $32.6 \rightarrow 37.3$ \\
        \bottomrule
    \end{tabular}
\end{table}

\paragraph{1B Online Serving and Saturated Throughput.}
On 1B, saturated prefill throughput improves by $1.55\times$ on 32 requests of 32K, $1.68\times$ on 16 requests of 64K, and $1.76\times$ on 8 requests of 128K. Under equal KV memory, saturated online throughput rises from about $2.4$ to $4.0$~req/s at fixed 64K prompts and from $1.67$ to $2.66$~req/s on mixed 32K--128K prompts, mirroring 9B.

\paragraph{Multi-GPU Parallel Scaling.}
Although our benchmarks run on a single GPU with TP1 and EP1, scaling to larger models under TP and EP reinforces HyBridge's advantage. Early-exit prefill skips not only upper-half compute for all non-final tokens, but also all corresponding TP AllReduce and MoE All-to-All collectives in upper layers. Because Stage~2 linear-state writing runs head-parallel locally on each GPU with no cross-GPU synchronization, theoretical prefill speedups are expected to hold or improve further in communication-heavy multi-GPU deployments.

\section{Equivalence Between Early-Exit and Full Prefill}
\label{app:equiv}

Early-exit prefill is mathematically identical to a full forward pass. We quantify numerical differences in our SGLang implementation on 1B HyBridge by launching two single-GPU servers from the exact same checkpoint that differ only in whether early exit is enabled. We compare top-20 next-token log-probabilities across 32 held-out documents at 7 prefix lengths from 2 to 4,000 tokens, giving 224 samples in total. We evaluate both cold-cache execution with a flushed prefix cache and warm-cache execution with increasing prefix lengths that reuse the prefix cache, using standard prefill's own cold-vs-warm difference as a control (Table~\ref{tab:app-equiv}).

\begin{table}[htbp]
    \centering
    \caption{Numerical equivalence between standard and early-exit prefill across 224 samples on 1B HyBridge.}
    \label{tab:app-equiv}
    \small
    \begin{tabular}{lccc}
        \toprule
        Comparison & $|\Delta\mathrm{logprob}|$ Mean / Median / P95 & Argmax Match & Top-20 Overlap \\
        \midrule
        Standard vs.\ Standard (repeat) & $0$ / $0$ / $0$ & $100.0\%$ ($224/224$) & $100\%$ \\
        Standard vs.\ Early-exit (cold cache) & $0.016$ / $0.003$ / $0.070$ & $98.7\%$ ($221/224$) & $98$--$100\%$ \\
        Standard vs.\ Early-exit (warm cache) & $0.011$ / $0.002$ / $0.061$ & $100.0\%$ ($224/224$) & $98$--$99\%$ \\
        Standard cold vs.\ warm cache & $0.020$ / $0.003$ / $0.082$ & $99.6\%$ ($223/224$) & $96$--$99\%$ \\
        \bottomrule
    \end{tabular}
\end{table}

Across mean, median, and P95 $|\Delta\mathrm{logprob}|$, early-exit prefill differs from standard prefill no more than standard prefill differs from itself across cold and warm prefix-cache paths, achieving $100.0\%$ ($224/224$) argmax agreement under prefix reuse. On 8 held-out 3,000-token prefixes decoded greedily for 64 steps, 6 trajectories match token-for-token. In the remaining 2, the top-1 and top-2 candidates at the divergence point were already nearly tied in standard prefill, with logprob gaps of $0.000$ and $0.063$. Because repeated runs of standard prefill are bit-identical, these minor discrepancies reflect bf16 floating-point rounding across distinct kernel paths. Furthermore, on end-to-end 9B RULER evaluation across 4K--128K (Appendix~\ref{app:longctx}), enabling early-exit prefill matches full prefill with an identical overall average of $71.1$ vs.\ $71.1$ and a maximum per-length difference of at most $0.1$ points.

\section{Training and Evaluation Details}
\label{app:train-eval}

\paragraph{Training and Evaluation Protocol.}
All scaling runs use paired pretraining with a $5\%$ linear warmup followed by a constant learning rate, holding batch size, data ordering, and optimizer settings strictly identical between Vanilla and HyBridge. Here TPP is computed over activated non-embedding parameters plus the output head. Main training losses are 500-step sliding-window means at $\mathrm{TPP}=200$, corresponding to steps 4,001--4,500 for 1B, 7,001--7,500 for 2B, 11,001--11,500 for 4B, and 23,501--24,000 for 9B. Remaining metrics are evaluated at the corresponding checkpoint, using step 5,000 as the nearest saved checkpoint for 1B. All 1B ablation and mechanism experiments in Sections~\ref{sec:exp-ablation} and~\ref{sec:exp-why}, including the gradient-detachment runs in Figure~\ref{fig:why}(b), are evaluated at step~9,536 ($\mathrm{TPP} \approx 440$).

\paragraph{Held-Out and Continuation Losses.}
Held-out text loss is evaluated on 4,000 fixed 4,096-token windows drawn from an unseen data shard, scoring only complete document segments starting from BOS to guarantee paired comparisons across models. Continuation loss scores only the trailing 1,024 tokens conditioned on a 3,072-token prefix across 400 held-out documents, matching early-exit prefill's operating regime and enabling direct evaluation of inference-time bounded replay.

\paragraph{Compute-Efficiency Fit.}
For each scale, we fit $L(t) = E + A t^{-k}$ to Vanilla's 500-step window averages after warmup and step 2,000, yielding maximum fit residuals below $0.004$. Equivalent Vanilla steps $t'$ are obtained by inverting the fit at HyBridge's window loss.

\section{Complete Design-Space Comparison}
\label{app:design-space}

This section expands Table~\ref{tab:design-space} and analyzes bounded-replay error for DeepSeek-V4.1-Flash~\citep{deepseek2026v41flash}. All compared models are 1B models trained from scratch to step~9,536 ($\mathrm{TPP} \approx 440$), with continuation loss defined in Appendix~\ref{app:train-eval}. Following its original specification, HySparse2~\citep{wei2026hysparse2} retains query-side short convolutions in upper KDA layers and therefore cannot exit early, so we include a separate row with query short convolutions removed. DeepSeek-V4.1-Flash is evaluated by applying inference-time trailing-window truncation of $W$ tokens to the upper half of the MLA-bridged model whose KDA layers otherwise recurse normally. Because bounded replay is defined only for continuations after a prefix, whole-sequence WikiText~\citep{merity2017wikitext} and LAMBADA~\citep{paperno2016lambada} metrics are marked with a dash in Table~\ref{tab:app-design-full}.

\begin{table}[htbp]
    \centering
    \caption{Full 1B design-space comparison at step~9,536 ($\mathrm{TPP} \approx 440$).}
    \label{tab:app-design-full}
    \scriptsize
    \setlength{\tabcolsep}{3.5pt}
    \begin{tabular}{llccccc}
        \toprule
        Method & Hybrid-Linear Extension & Cont.\ $\Delta$ & 64K Bound & KV Saved & WikiText PPL & LAMBADA Acc \\
        \midrule
        Vanilla & Independent KV \& state & $0$ & $1.00\times$ & $0\%$ & $16.54$ & $35.8\%$ \\
        MLA-bridge only & Bridged KV, normal KDA & $-0.0092 \pm 0.0014$ & $1.00\times$ & $0\%$ & $16.37$ & $34.7\%$ \\
        HySparse2~\citep{wei2026hysparse2} & Bridged KV, rewritten state & $-0.0098 \pm 0.0014$ & $1.00\times$ & $0\%$ & $16.31$ & $37.0\%$ \\
        HySparse2 (no $q$-conv) & Bridged KV, rewritten state & $-0.0120 \pm 0.0014$ & $1.90\times$ & $0\%$ & $16.25$ & $38.8\%$ \\
        DeepSeek-V4.1-Flash ($W\!=\!128$) & Bridged KV + bounded replay & $+0.0122 \pm 0.0015$ & $1.90\times$ & $0\%$ & --- & --- \\
        CLA / YOCO~\citep{brandon2024cla,sun2024yoco} & Shared KV, shared state & $+0.0061 \pm 0.0013$ & $1.90\times$ & $50\%$ & $16.60$ & $34.5\%$ \\
        \textbf{HyBridge} & \textbf{Shared KV, rewritten state} & $\bm{-0.0140 \pm 0.0014}$ & $\bm{1.90\times}$ & $\bm{50\%}$ & $\bm{16.23}$ & $\bm{39.3\%}$ \\
        \bottomrule
    \end{tabular}
\end{table}

Among schemes supporting early exit, only HyBridge and query-conv-free HySparse2 improve upon Vanilla, and only HyBridge also halves the KV cache (Table~\ref{tab:app-design-full}).

\paragraph{Bounded-Replay Error Analysis.}
Table~\ref{tab:app-replay} measures continuation-loss increases at step~5,000 when truncating upper-half execution to the trailing $W$ tokens relative to each model's own full forward pass. Vanilla cannot be truncated cleanly. MLA-bridging greatly shrinks the truncation penalty because upper layers already read lower-half hidden states, yet the error widens with training. Specifically, at $W=128$, continuation $\Delta$ relative to Vanilla worsens from $+0.0045$ at step~5,000 to $+0.0122$ at step~9,536. We evaluate bounded replay without replay-aware training because, for linear attention, every continuation position would require constructing a separate truncated recurrent state over its own trailing $W$ tokens, precluding standard chunk-parallel linear recurrence during training. Even with training-time approximation, truncating outside $W$ discards long-range contributions to upper states. Rewriting KDA states from $H_s$ incurs zero truncation error because upper caches never depend on upper-half intermediate tokens.

\begin{table}[htbp]
    \centering
    \caption{Continuation-loss increase from truncating upper-half recomputation to the trailing $W$ tokens on 1B at step~5,000.}
    \label{tab:app-replay}
    \small
    \begin{tabular}{lcccc}
        \toprule
        Model & Full Forward & $W=128$ & $W=512$ & $W=2048$ \\
        \midrule
        Vanilla & $2.1415$ & $+0.1998$ & $+0.1259$ & $+0.0364$ \\
        MLA-bridge only & $2.1311$ & $+0.0149$ & $+0.0083$ & $+0.0030$ \\
        KDA state written from $H_s$ & $2.1359$ & $0$ & $0$ & $0$ \\
        \bottomrule
    \end{tabular}
\end{table}

\section{9B Long-Context Continual Pretraining}
\label{app:longctx}

\paragraph{Recipe and Evaluation.}
Both 9B Vanilla and HyBridge resume from their $\mathrm{TPP}=200$ checkpoints together with full optimizer states, and continue pretraining on 32K long-context data for $\approx 20$B tokens under identical data ordering and hyperparameters, including cosine learning-rate decay. Position-bucketed NLL in Table~\ref{tab:bucket-nll} averages over 1,000 held-out documents exceeding 32K tokens, truncated to the first 32,768 tokens.

\paragraph{Complete RULER Comparison.}
Table~\ref{tab:app-ruler-full} expands Table~\ref{tab:ruler-9b} to include the 4K-pretrained checkpoints as well as 32K-extended HyBridge evaluated with early-exit prefill enabled.

\begin{table}[htbp]
    \centering
    \caption{Full RULER average scores for 9B models before and after 32K continual pretraining.}
    \label{tab:app-ruler-full}
    \small
    \begin{tabular}{lccccccc}
        \toprule
        Model & 4K & 8K & 16K & 32K & 64K & 128K & Avg \\
        \midrule
        Vanilla (4K pretrained) & $75.6$ & $49.7$ & $29.6$ & $15.6$ & $12.9$ & $10.9$ & $32.4$ \\
        HyBridge (4K pretrained) & $76.9$ & $58.7$ & $27.6$ & $11.2$ & $5.5$ & $5.7$ & $30.9$ \\
        Vanilla + 32K continual pretraining & $84.0$ & $81.3$ & $77.2$ & $72.0$ & $55.6$ & $42.5$ & $68.8$ \\
        HyBridge + 32K continual pretraining & $83.5$ & $79.2$ & $76.6$ & $71.1$ & $\bm{63.4}$ & $\bm{52.9}$ & $\bm{71.1}$ \\
        HyBridge + 32K (early-exit prefill) & $83.5$ & $79.2$ & $76.6$ & $71.1$ & $\bm{63.4}$ & $\bm{53.0}$ & $\bm{71.1}$ \\
        \bottomrule
    \end{tabular}
\end{table}

At the 4K-pretrained stage, HyBridge matches or exceeds Vanilla at and near the training length, while both models fail at 16K and beyond, scoring below 30 with HyBridge decaying slightly faster. Once calibrated into the usable long-context regime via 32K continual pretraining, the extrapolation trend reverses. HyBridge closely tracks Vanilla over 4K--32K and opens a wide lead at 64K and 128K. A plausible mechanism is the dual amplification behavior of a shared mid-network cache. Before long-context training, neither layer~15's KV cache nor $H_{16}$ has observed sequences far beyond 4K, so out-of-distribution shift at this single bottleneck can be amplified across all upper layers at 16K and above. After 32K calibration, however, reading a single long-range-calibrated NoPE MLA cache across all upper full-attention layers suppresses the progressive drift that accumulates when deep layers independently rewrite KV caches from drifting deep hidden states.

Subtask breakdowns at 64K and 128K confirm that HyBridge's gain is systematic rather than driven by isolated tasks, concentrating on multi-needle, multi-value, and multi-query retrieval (NIAH) and frequent-word extraction (FWE). Across all 8 NIAH subtasks, HyBridge leads Vanilla on 7, averaging $81.0$ vs.\ $68.1$ ($+12.9$) at 64K and $68.6$ vs.\ $51.4$ ($+17.2$) at 128K. The largest margins appear on \texttt{niah\_multikey\_1} at $89.4$ vs.\ $65.8$ on 64K and $85.2$ vs.\ $51.8$ on 128K, \texttt{niah\_multikey\_2} at $82.0$ vs.\ $69.4$ and $56.0$ vs.\ $15.2$, \texttt{niah\_multivalue} at $78.0$ vs.\ $41.4$ and $52.2$ vs.\ $26.8$, \texttt{niah\_multiquery} at $75.8$ vs.\ $45.1$ and $53.1$ vs.\ $32.9$, and \texttt{niah\_single\_3} at $99.6$ vs.\ $90.0$ and $98.2$ vs.\ $83.0$. HyBridge also leads \texttt{fwe} by $+13.9$ points at 64K ($49.3$ vs.\ $35.4$) and $+14.0$ points at 128K ($45.7$ vs.\ $31.7$), while matching Vanilla on QA subtasks SQuAD and HotpotQA. This pattern aligns with the cache-drift hypothesis. Exact retrieval and frequency aggregation depend heavily on stable long-range key--value alignment, where Vanilla's deep independent KV writes degrade sharply beyond 32K. For example, \texttt{niah\_multikey\_2} plunges from $96.4$ at 32K to $15.2$ at 128K, whereas HyBridge queries a single 32K-calibrated layer-15 NoPE cache. Switching HyBridge to early-exit prefill changes scores by at most $0.1$ points at every length.

\paragraph{Language Modeling Metrics Before and After Continual Pretraining.}
Table~\ref{tab:app-lm-ext} summarizes held-out text loss, WikiText~\citep{merity2017wikitext}, LAMBADA~\citep{paperno2016lambada}, and PG19~\citep{rae2020pg19} before and after 32K extension. Both models see an upward shift of roughly $0.045$ in held-out text loss due to distribution differences between continual-pretraining and base-pretraining data. Both before and after continual pretraining, HyBridge maintains consistent margins over Vanilla in held-out text loss, lower by $0.0056$ and $0.0061$, WikiText token PPL, lower by $0.08$ and $0.09$, LAMBADA PPL, lower by $0.09$ and $0.30$, and PG19 NLL, lower by $0.006$ in both stages. Notably, because this 32K continual-pretraining stage undergoes full cosine learning-rate annealing, the fact that HyBridge's held-out loss lead slightly widens from $-0.0056$ to $-0.0061$ alongside its $+7.8$ to $+10.4$ RULER extrapolation gains provides direct evidence that advantages established during constant-LR pretraining remain robust after annealing.

\begin{table}[htbp]
    \centering
    \caption{9B language modeling metrics before and after 32K continual pretraining with cosine LR decay.}
    \label{tab:app-lm-ext}
    \small
    \begin{tabular}{lcccc}
        \toprule
        Metric & Vanilla Pre & Vanilla Post & HyBridge Pre & HyBridge Post \\
        \midrule
        Held-out text loss & $1.7650$ & $1.8106$ & $\bm{1.7594}$ & $\bm{1.8045}$ \\
        WikiText token PPL & $9.96$ & $9.48$ & $\bm{9.88}$ & $\bm{9.39}$ \\
        LAMBADA PPL / Acc & $8.32$ / $53.9\%$ & $8.38$ / $55.3\%$ & $\bm{8.23}$ / $\bm{54.6\%}$ & $\bm{8.08}$ / $\bm{55.4\%}$ \\
        PG19 NLL & $2.763$ & $2.748$ & $\bm{2.757}$ & $\bm{2.742}$ \\
        \bottomrule
    \end{tabular}
\end{table}

\section{Proofs of Propositions}
\label{app:proofs}

We provide complete statements and proofs for Propositions~\ref{prop:full-absorb} and~\ref{prop:linear-imposs} from Section~\ref{sec:method-theory}. Both propositions operate under a single-layer abstraction in which per-position write parameters, namely keys and values for full attention and $k_t, v_t, \alpha_t, \beta_t$ for linear attention, together with readout queries are treated as free inputs. The reader denotes an arbitrary mapping, not limited to linear maps, depending only on the cache and the current-position input. In a deep network, the current-position hidden state of the reading layer also carries partial prefix information routed through other layers. Proposition~\ref{prop:linear-imposs} therefore characterizes the information irretrievably lost by the shared linear-state channel itself, which could only be compensated by crowding it into the much lower-dimensional current-token hidden state.

\subsection{Proposition 1}
\label{app:prop1}

\begin{restatedprop}{\ref{prop:full-absorb}}
Suppose the target keys and values of layer~$l$ satisfy $k_j^{(l)} = M k_j^{(m)}$ and $v_j^{(l)} = N v_j^{(m)}$ per head for all positions~$j$. Setting $W_Q' = M^\top W_Q^{(l)}$ and $W_O' = W_O^{(l)} N$, layer~$l$ reading layer~$m$'s cache with $(W_Q', W_O')$ produces outputs identical to reading its own cache with $(W_Q^{(l)}, W_O^{(l)})$ at every position. When Rotary Position Embeddings (RoPE)~\citep{su2024roformer} are applied, the same holds provided $M$ commutes with every rotation matrix $R_j$. When all frequencies satisfy distinct $\cos\theta_f$ and $\sin\theta_f \neq 0$, such as standard RoPE with distinct $\theta_f \in (0,\pi)$, this holds if and only if $M$ acts as a scaled 2D rotation on each frequency subspace.
\end{restatedprop}

\begin{proof}
At position~$t$, layer~$l$'s original attention score against its own cache is
\[
q_t^\top k_j^{(l)} = \bigl(W_Q^{(l)} x_t\bigr)^\top M k_j^{(m)} = \bigl(M^\top W_Q^{(l)} x_t\bigr)^\top k_j^{(m)},
\]
which matches the score computed with $W_Q'$ against layer~$m$'s cache, yielding identical attention weights $a_{tj}$. The output therefore satisfies
\[
W_O^{(l)} \sum_{j \le t} a_{tj} v_j^{(l)} = W_O^{(l)} N \sum_{j \le t} a_{tj} v_j^{(m)} = W_O' \sum_{j \le t} a_{tj} v_j^{(m)}.
\]
When multiple query heads share one KV head as in GQA or MLA, each query head may carry its own $(M, N)$, absorbed into that head's query projection and corresponding column block of $W_O$. For MLA caching a low-rank latent $c_j$, a target latent $M c_j^{(m)}$ is absorbed directly into the up-projection matrices $U_K, U_V$, and RoPE commutativity constrains only the decoupled positional sub-vector.

Under RoPE, the score becomes $(R_t q_t)^\top R_j M k_j^{(m)}$. If $M$ commutes with every $R_j$, then $R_t^\top = R_{-t}$ implies $M^\top$ also commutes with every $R_t$, giving $(R_t q_t)^\top R_j M k_j^{(m)} = (R_t M^\top q_t)^\top R_j k_j^{(m)}$, so the equivalence holds unchanged. Here $R_j$ is block-diagonal with 2D rotation blocks of angle $j\theta_f$. When $\cos\theta_f$ are pairwise distinct and $\sin\theta_f \neq 0$, the complex eigenvalues $e^{\pm \mathrm{i}\theta_f} = \cos\theta_f \pm \mathrm{i}\sin\theta_f$ of $R_1$ are distinct across 2D subspaces. Any matrix commuting with $R_1$ must therefore preserve each 2D subspace and commute with 2D rotation within it. Such matrices take the form $aI + bJ$, with $J$ the $90^\circ$ rotation, and commute with all $R_j$.
\end{proof}

\paragraph{Remark.}
Under RoPE, absorbable linear maps are restricted to per-frequency scaled rotations. In hybrid linear-attention architectures, linear layers already encode positional structure, so full-attention layers frequently adopt NoPE, as in Kimi Linear~\citep{kimiteam2025kimilinear} and Kimi K3~\citep{kimiteam2026kimik3}, avoiding this restriction entirely.

\subsection{Proposition 2}
\label{app:prop2}

Following Section~\ref{sec:bg-readwrite}, write the gated delta rule used in Gated DeltaNet and KDA as
\[
S_t = \bigl(I - \beta_t k_t k_t^\top\bigr)\,\mathrm{Diag}(\alpha_t)\,S_{t-1} + \beta_t k_t v_t^\top, \qquad S_0 = 0,
\]
with $\alpha_t \in (0,1]^{d_k}$, $\beta_t \in (0,1)$ potentially input-dependent, and readout $S_t^\top q_t$. Dropping the delta term and write scale recovers decaying linear attention such as GLA~\citep{yang2024gla}. Replacing $\gamma_\tau$ by $\alpha_{\tau,i}$ and the factor $\beta_t$ in $w_t$ by $1$ leaves the statement and proof identical.

\begin{restatedprop}{\ref{prop:linear-imposs}}
\begin{enumerate}
    \item[(a)] For decay-free, delta-free linear attention $S_t = \sum_{j \le t} k_j v_j^\top$, if $k_j^{(l)} = M k_j^{(m)}$ and $v_j^{(l)} = N v_j^{(m)}$, then $S_t^{(l)} = M S_t^{(m)} N^\top$ for all~$t$, so reading $S^{(m)}$ absorbs $M, N$ at the read side exactly as in Proposition~\ref{prop:full-absorb}.
    \item[(b)] For gated delta layers with sequence length $T \ge 3$, suppose both layers receive identical keys and $v_t^{(l)} = N v_t^{(m)}$ with invertible $N$. Consider inputs where every key equals the same standard basis vector $e_i$, and define position~$t$'s weight in the final state as
    \[
    w_t = \beta_t \prod_{\tau = t+1}^{T} \gamma_\tau,\qquad \gamma_\tau = (1 - \beta_\tau)\,\alpha_{\tau,i}.
    \]
    If there exist two positions $1 \le t < t' < T$ such that $w_{t'}^{(m)} \neq 0$ and $w_t^{(l)} w_{t'}^{(m)} \neq w_{t'}^{(l)} w_t^{(m)}$, meaning the two layers assign non-proportional relative weights to these two historical positions, then there exist two input sequences with identical final-token inputs that produce identical $S_T^{(m)}$ yet distinct $S_T^{(l)}$. Hence no mapping $F$ satisfies $S_T^{(l)} = F(S_T^{(m)})$ for all inputs, and whenever $e_i^\top q_T \neq 0$, no reader observing only $(S_T^{(m)}, x_T)$ can reproduce layer~$l$'s output.
    \item[(c)] In particular, if $T \ge 3$ and both layers use input-independent constants $\alpha_i \in (0,1]$ and $\beta \in (0,1)$, so that the effective decay satisfies $\gamma_i = (1-\beta)\alpha_i \in (0,1)$ and $w_t = \beta \gamma_i^{T-t} > 0$ for all $t$, then the condition in~(b) is equivalent to $\gamma_i^{(l)} \neq \gamma_i^{(m)}$. Proposition~\ref{prop:linear-imposs} in the main text is the special case of~(a) and~(b)--(c) with $M = N = I$.
\end{enumerate}
\end{restatedprop}

\begin{proof}
\textbf{(a)} For any~$t$,
\[
S_t^{(l)} = \sum_{j \le t} M k_j^{(m)} \bigl(N v_j^{(m)}\bigr)^\top = M S_t^{(m)} N^\top.
\]
The readout satisfies $W_O^{(l)} S_t^{(l)\top} q_t = W_O^{(l)} N S_t^{(m)\top} M^\top q_t$, which is reproduced by $W_Q' = M^\top W_Q^{(l)}$ and $W_O' = W_O^{(l)} N$.

\textbf{(b)} When every key equals $e_i$, the transition $(I - \beta_\tau e_i e_i^\top)\mathrm{Diag}(\alpha_\tau)$ scales row~$i$ of the state by $\gamma_\tau$, while all other rows start at zero and receive zero writes, remaining identically zero. Unrolling the recurrence with empty products set to~$1$ yields $S_{T,i} = \sum_{t=1}^{T} w_t v_t^\top$.

Fix a first input sequence, and construct a second sequence that perturbs only the values at positions $t$ and $t'$ while keeping all keys, $\alpha$, and $\beta$ unchanged. Under free write parameters, all weights $w$ remain identical across both sequences, and we set
\[
v_t^{(m)} \mapsto v_t^{(m)} + \delta,\qquad
v_{t'}^{(m)} \mapsto v_{t'}^{(m)} - \frac{w_t^{(m)}}{w_{t'}^{(m)}}\,\delta,\qquad \delta \neq 0,
\]
with target values updated correspondingly via $v^{(l)} = N v^{(m)}$. The change in the source state is $w_t^{(m)}\delta - w_{t'}^{(m)} \cdot \frac{w_t^{(m)}}{w_{t'}^{(m)}}\delta = 0$, so both sequences yield the exact same $S_T^{(m)}$. In contrast, row~$i$ of the target state shifts by
\[
\Delta S_{T,i}^{(l)} = \left(w_t^{(l)} - w_{t'}^{(l)} \frac{w_t^{(m)}}{w_{t'}^{(m)}}\right) (N\delta)^\top = c\,(N\delta)^\top,
\]
where $c = \bigl(w_t^{(l)} w_{t'}^{(m)} - w_{t'}^{(l)} w_t^{(m)}\bigr) / w_{t'}^{(m)} \neq 0$. Because $N$ is invertible, $N\delta \neq 0$, so $\Delta S_T^{(l)} \neq 0$. Since one $S_T^{(m)}$ corresponds to two distinct $S_T^{(l)}$, no function $F$ can map $S_T^{(m)}$ to $S_T^{(l)}$.

Because $t' < T$, both sequences share identical final-token inputs, so any reader seeing only $(S_T^{(m)}, x_T)$ must emit the same output on both sequences. Meanwhile, layer~$l$'s native readout $S_T^{(l)\top} q_T$ changes by $c(e_i^\top q_T) N\delta$, which is nonzero whenever $e_i^\top q_T \neq 0$. Suppose readout is followed by per-head normalization, output gating, and output projection $W_O^{(l)}$. Provided the value dimension satisfies $d_v \ge 2$, the output gate is nonzero, and $W_O^{(l)}$ is non-degenerate on that head, one can choose $\delta$ so that $N\delta$ is not collinear with the original head readout. Since per-head normalization removes only scalar rescaling along the original direction, the post-normalization difference remains nonzero and can be chosen outside $\ker(W_O^{(l)})$. Hence no reader can reproduce layer~$l$'s outputs on both sequences.

\textbf{(c)} With constant $\alpha_i \in (0,1]$ and $\beta \in (0,1)$, we have $\gamma_\tau \equiv \gamma_i \in (0,1)$ and $w_{t'}^{(m)} = \beta^{(m)}(\gamma_i^{(m)})^{T-t'} > 0$ for all $1 \le t < t' < T$, while
\[
w_t^{(l)} w_{t'}^{(m)} - w_{t'}^{(l)} w_t^{(m)} = \beta^{(l)} \beta^{(m)} (\gamma_i^{(l)})^{T-t'} (\gamma_i^{(m)})^{T-t'} \Bigl((\gamma_i^{(l)})^{t'-t} - (\gamma_i^{(m)})^{t'-t}\Bigr).
\]
Since every coefficient and effective decay is strictly positive, this difference is nonzero if and only if $\gamma_i^{(l)} \neq \gamma_i^{(m)}$, and taking $t' = t + 1$ confirms sufficiency.
\end{proof}

\end{document}